\documentclass[10pt,a4paper]{article}
\usepackage{grffile}

\usepackage{iftex}
\ifPDFTeX
  \pdftrailerid{}
\fi
\usepackage[T1]{fontenc}
\usepackage[utf8]{inputenc}
\usepackage[dvipsnames,table]{xcolor}
\usepackage{soul}
\usepackage{booktabs,array}
\usepackage[table]{xcolor}
\definecolor{tablehead}{HTML}{EDF0F2}
\newcolumntype{P}[1]{>{\raggedright\arraybackslash}p{#1}}
\usepackage{amsmath,amssymb,graphicx,booktabs,tabularx,array,multirow}
\usepackage{caption,float,placeins,needspace,enumitem}
\usepackage[most]{tcolorbox}
\usepackage[numbers,sort&compress]{natbib}
\usepackage{style/qwenpaw-data}

\usetikzlibrary{arrows.meta,positioning}
\usepackage{bookmark}
\usepackage{footnotehyper}
\usepackage[table]{xcolor}
\definecolor{QwenPawHighlight}{HTML}{E6F3EF}

\usepackage{todonotes}

\renewcommand{\emph}[1]{\textit{\textbf{#1}}}

\newcommand{\ie}{\textit{i.e.}}

\makesavenoteenv{tcolorbox}
\definecolor{reportink}{HTML}{293C55}
\definecolor{reportblue}{HTML}{607DA2}
\definecolor{reportlight}{HTML}{F1F4F8}
\definecolor{sectioncolor}{HTML}{505D90}
\definecolor{subsectioncolor}{HTML}{606FA0}
\definecolor{mypurple}{HTML}{505D90}
\definecolor{absborder}{HTML}{8996BA}
\definecolor{absbg}{HTML}{F5F6FB}

\colorlet{takeawaybg}{reportblue!11!white}
\colorlet{takeawaylabelbg}{reportblue!27!white}

\setcitestyle{numbers,square,citesep={,}}
\newcommand{\reporttitle}{\vspace{5.5em} \textsc{QwenPaw-Data 2.0}: An Agentic Data System for \\ \vspace{0.5em} Reliable and Adaptive Enterprise Analytics \\ \vspace{2em}  \textsl{Technical Report} }
\newcommand{\reportauthor}{\vspace{-0.2em}}
\hypersetup{pdftitle={QwenPaw-Data 2.0: An Agentic Data System for Reliable and Adaptive Enterprise Analytics},pdfsubject={Technical Report},pdfauthor={QwenPaw-Data Team, Alibaba Group},colorlinks=true,linkcolor=qpLink,citecolor=qpLink,urlcolor=qpLink}
\DeclareCaptionFont{qplabel}{\color{qpNavy}}
\renewcommand{\arraystretch}{1.15}
\newcolumntype{Y}{>{\raggedright\arraybackslash}X}

\setlist[itemize]{leftmargin=1.2em,itemsep=2pt,topsep=3pt,parsep=0pt}
\makeatletter
\let\reportsection\section
\renewcommand{\section}{\Needspace{6\baselineskip}\reportsection}
\let\reportsubsection\subsection
\renewcommand{\subsection}{\Needspace{4\baselineskip}\reportsubsection}
\makeatother
\title{{\fontsize{19}{23}\fontfamily{phv}\selectfont\bfseries\color{black}\reporttitle}}
\author{\normalsize \reportauthor}
\date{}
\begin{document}
\nocite{openai_codex,anthropic_claude_code,microsoft_fabric_data_agent,snowflake_cortex_analyst,databricks_genie,google_bigquery_conversational_analytics,google_looker_conversational_analytics,anthropic_self_service_analytics,alibaba_quickbi_smartq,aws_quicksight_generative_bi,chong2026evoontology,zeng2026qwenpawdata,google_gemini_cli,salesforce_tableau_agent,microsoft_powerbi_copilot,snowflake_cortex_agents,qwenpawrepo,dabsubmissions,birdinteract,birdleaderboard,kramabench,dacomp,dab,dableaderboard,kramaleaderboard,dataspace,dataspaceleaderboard}
\thispagestyle{empty}
\begin{tikzpicture}[remember picture,overlay]
  \shade[left color=qpBlue,right color=qpBrand] (current page.north west) rectangle ([yshift=-0.16cm]current page.north east);
  \fill[qpOrange] ([xshift=-3.2cm]current page.north east) rectangle ([yshift=-0.16cm]current page.north east);
  \node[anchor=north west,inner sep=0pt] at ([xshift=2.5cm,yshift=-1.9cm]current page.north west)
    {\includegraphics[height=1.2cm]{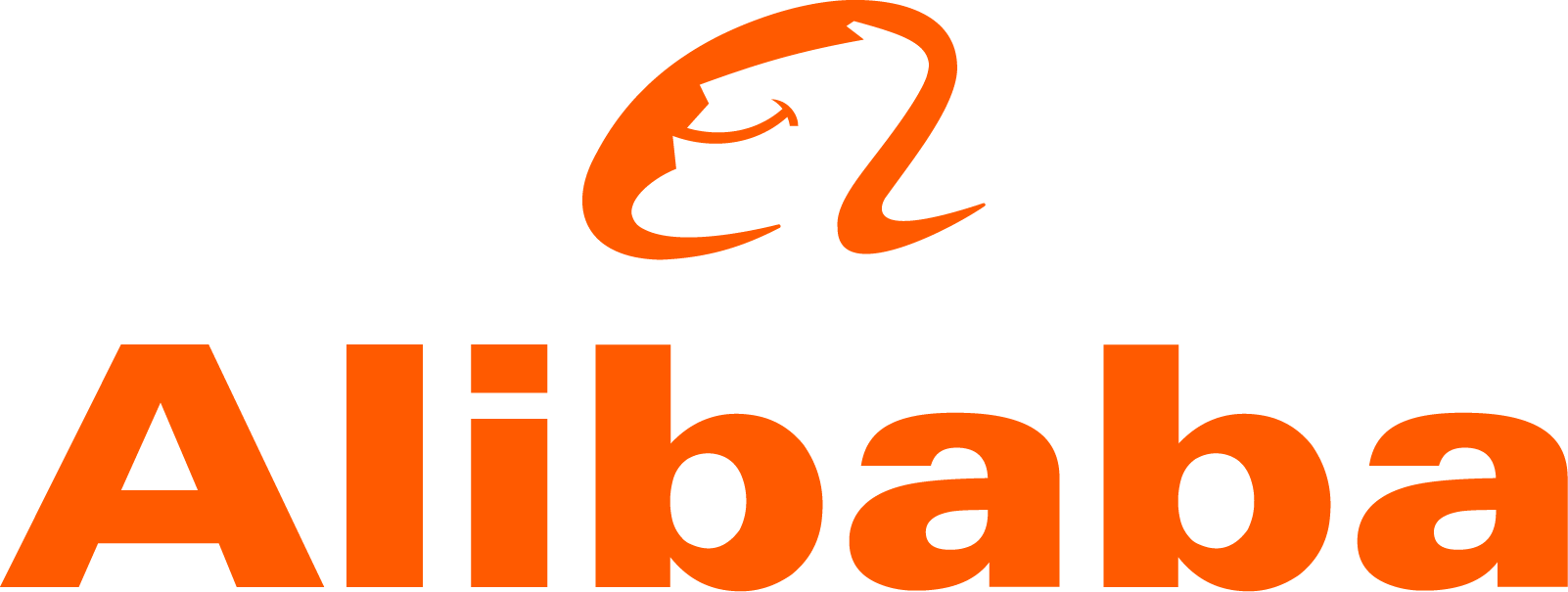}};
  \node[anchor=north west,inner sep=0pt] at ([xshift=6.5cm,yshift=-2.125cm]current page.north west)
    {\includegraphics[height=0.75cm]{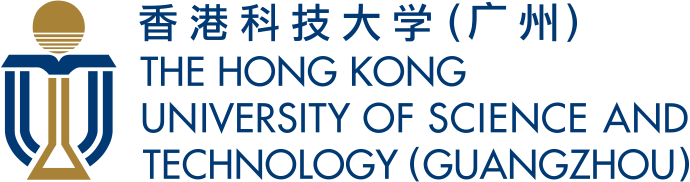}};
  \node[anchor=north west,inner sep=0pt] at ([xshift=2.5cm,yshift=-4.2cm]current page.north west)
    {\includegraphics[width=16cm]{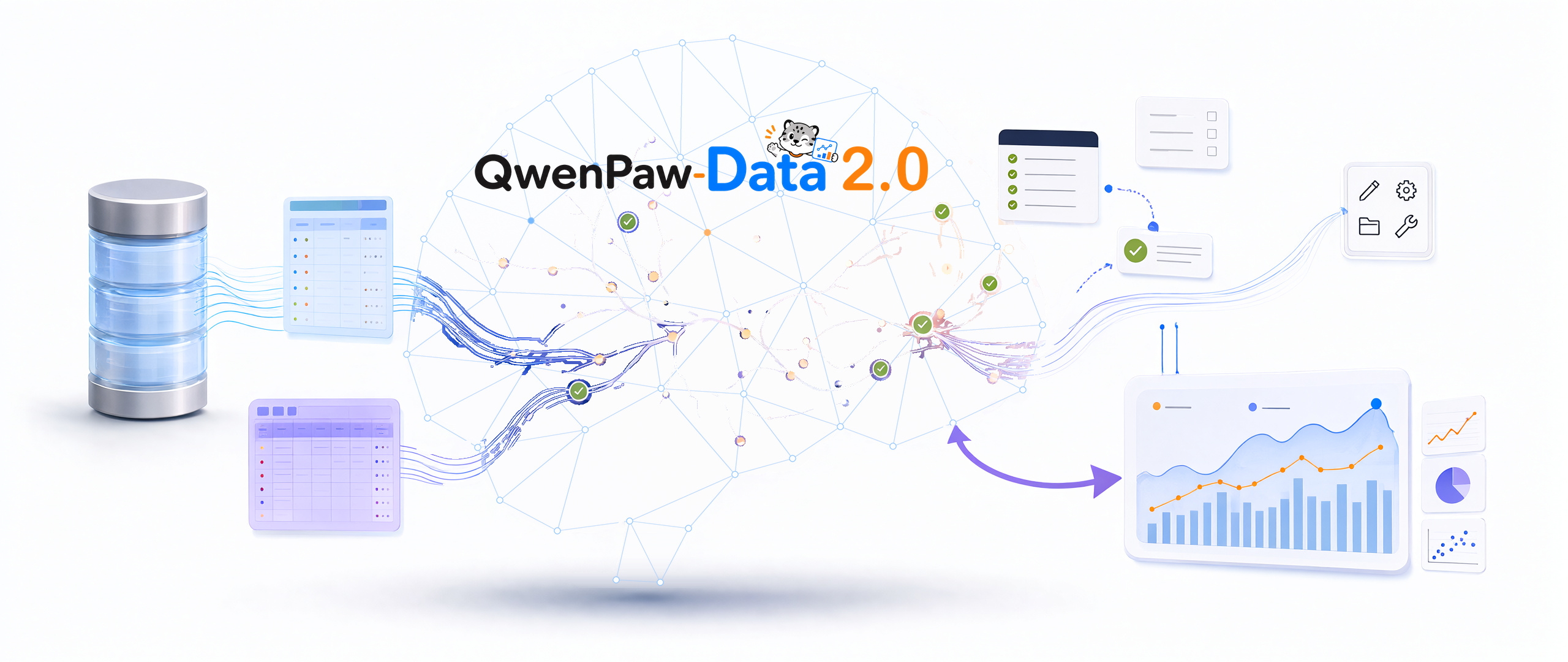}};
  \node[anchor=north west,inner sep=0pt,text width=16cm,align=left] at ([xshift=2.5cm,yshift=-12.3cm]current page.north west) {%
    {\fontsize{21}{29}\fontfamily{phv}\selectfont\bfseries\color{qpInk}\textsc{QwenPaw-Data 2.0}: An Agentic Data System for\\ Reliable and Adaptive Enterprise Analytics\par}%
    \vspace{14pt}\qpaccentbar\par\vspace{12pt}%
    {\fontsize{14}{17}\fontfamily{phv}\selectfont\color{qpBlue}\textsl{Technical Report}\par}};
  \draw[qpRule,line width=0.5pt] ([xshift=2.5cm,yshift=4.3cm]current page.south west) -- ([xshift=-2.5cm,yshift=4.3cm]current page.south east);
  \node[anchor=north west,inner sep=0pt,align=left] at ([xshift=2.5cm,yshift=3.75cm]current page.south west) {%
    {\sffamily\bfseries\fontsize{13}{16}\selectfont\color{qpInk}Released by QwenPaw-Data Team}\\[5pt]
    {\sffamily\fontsize{11.5}{14}\selectfont\color{qpMuted}Alibaba Group}\\[4pt]
    {\sffamily\fontsize{8.5}{11}\selectfont\color{qpMuted}The Hong Kong University of Science and Technology (Guangzhou)}};
  \node[anchor=north east,inner sep=0pt,align=right] at ([xshift=-2.5cm,yshift=3.75cm]current page.south east) {%
    {\sffamily\fontsize{11.5}{16}\selectfont\color{qpMuted}December 20th, 2026}};
\end{tikzpicture}
\phantomsection\label{fig:frontlogo}
\definecolor{headingblue}{HTML}{515F91}
\newcommand{\customheading}[1]{\qpfrontheading{#1}}
\null
\clearpage

\vspace*{0.5cm}
\qpfrontheading{Authors and Contributors (Listed in Alphabetical Order)}

\begingroup
\setlength{\fboxsep}{16pt}
\noindent\colorbox{qpPanel}{\begin{minipage}{\dimexpr\linewidth-2\fboxsep\relax}
\fontsize{13}{16}\selectfont\color{black}
\renewcommand{\arraystretch}{1.45}
\newcommand{\affname}[2]{\mbox{\qpname{#1}\textsuperscript{\fontsize{8}{9}\selectfont #2}}}
\noindent
\begin{tabular}{@{}p{0.32\linewidth}@{\hspace{0.02\linewidth}}p{0.32\linewidth}@{\hspace{0.02\linewidth}}p{0.32\linewidth}@{}}
\affname{Bolin DING}{1}     & \affname{Ling DING}{1}      & \affname{Zhihao DING}{1} \\
\affname{Zhongjun DING}{1}  & \affname{Yuntao HONG}{1,*}  & \affname{Weidan KONG}{1} \\
\affname{Boyan LI}{2}       & \affname{Zhuowen LIANG}{1}  & \affname{Xuankun LIAO}{1} \\
\affname{Xiaotian LIN}{2}   & \affname{Dandan LIU}{1}     & \affname{Yuyu LUO}{2} \\
\affname{Yinan MEI}{1}      & \affname{Jiazhen PENG}{1}   & \affname{Yunxiang SU}{1} \\
\affname{Qifeng WANG}{1}    & \affname{Qihang WANG}{1}    & \affname{Yiming WANG}{1} \\
\affname{Lianggui WENG}{1}  & \affname{Tianjing ZENG}{1,*}& \affname{Wei ZHANG}{1} \\
\affname{Xiaojian ZHANG}{1} & \affname{Yilei ZHANG}{1}    & \affname{Jingren ZHOU}{1} \\
\affname{Jingyu ZHU}{1}     & \affname{Junhao ZHU}{1}     & \affname{Rong ZHU}{1,*} \\
\end{tabular}
\end{minipage}}
\endgroup

\vspace{0.8em}
{\sffamily\fontsize{11}{14}\selectfont\color{black}
\noindent\textsuperscript{1}Alibaba Group --- \textbf{First Affiliation}\par
\noindent\textsuperscript{2}The Hong Kong University of Science and Technology (Guangzhou)\par}

\vspace{0.6em}

{\sffamily\color{qpMuted}\text{\large *: Corresponding Authors.} 

{\large Primary Contact: {\color{qpLink}\texttt{qwenpawdata@alibabacloud.com}}}\par}

\clearpage

\qpfrontheading{ABSTRACT}

\begingroup
\fontsize{11}{14}\selectfont
\setlength{\parskip}{0.5em}

Enterprise analytics requires more than executable queries: business definitions change, user intent develops through interaction, and recurring tasks expose limitations in analytical methods. We present QwenPaw-Data 2.0, a manageable and evolvable agentic data system that connects evidence-grounded analysis within tasks to governed improvement across tasks. Our central insight is that sustained analytical quality requires coordinating enterprise knowledge, professional methods, execution evidence, and assessed experience, rather than treating each request as an isolated question-to-answer pipeline. \emph{To this end, we derive three design principles---data-native operation, intent resolution, and human--harness co-evolution---and connect them to adaptive semantic grounding, context-aware intent resolution, and controlled harness evolution.}

The system realizes these principles through four coordinated components. An ontology-based databridge links business concepts, computational definitions, physical data, and scoped user context through knowledge, metadata, and user graphs. Skill-hub organizes reusable analytical methods hierarchically, from routing and planning to workflows and atomic operations, while keeping enterprise-specific definitions in databridge. Host materializes analytical plans into dependency-aware execution, retains task state and traceable artifacts, and supports user intervention and recovery. Self-judge independently assesses whether delivered results satisfy the agreed requirements and are supported by evidence. Beyond individual tasks, a proposed cross-task improvement framework places recursive self-improvement (RSI) at its core: defect fixing, asset evolution, and harness upgrade are coupled with shared observability, evaluation, scoped review, and versioned release, so that task experience can inform reusable support without turning every correction into a system change.

Evaluation across five public benchmarks demonstrates strong end-to-end performance in data question answering, interactive database tasks, multi-stage pipelines, verifiable workspace analytics, and open-ended reporting. QwenPaw-Data achieves 90.33\% general-track pass@1 on UCB DataAgentBench with a closed-weight model and 82.01\% with an open-weight model, leading both reported comparisons. On BIRD-INTERACT, it ranks first overall on all three Lite metrics and second overall on Full, where it also leads systems using models developed in China. On DAComp-DA, the base score of 62.38\% exceeds the strongest reported baseline by 11.54 percentage points, and experience reuse raises it to 63.16\%. On MIT KramaBench, covering 104 challenges over 1{,}700 files from 24 sources, reuse improves the score from 68.32 to 76.82 with Qwen3.7-Max unchanged, above the human-expert reference of 76.75 and 3.12 points ahead of the strongest competing system. On DataSpace, with Qwen4-Max unchanged, experience reuse raises task accuracy from 92.44\% to 93.90\%, a gain of 1.46 percentage points, ranking first in the reported leaderboard, 0.49 percentage points ahead of AskRUI. The fixed-model gains on KramaBench and DataSpace show that reviewed analytical experience can improve complete data-processing workflows.

Together, these findings establish the breadth of the system's analytical capabilities and the measured value of reusable experience, providing an empirical foundation and a governed path toward sustained enterprise analytics.

\vspace{0.3em}\noindent{\color{qpRule}\rule{\linewidth}{0.5pt}}\par\vspace{0.2em}
\noindent{\sffamily\fontsize{11}{14}\selectfont{\bfseries\color{qpInk}Open-Source Repository:}
\url{https://github.com/agentscope-ai/QwenPaw-Data}}

\endgroup

\clearpage
\begingroup
\fontsize{10}{12}\selectfont
\setlength{\parskip}{0pt}
\hypersetup{linkcolor=qpInk}
\tableofcontents
\endgroup

\clearpage

\section{Introduction}
\label{sec:intro}

Enterprise analytics turns business questions into data operations and conclusions that inform decisions. Language-model-based agents can increasingly carry out this work, but a useful analytical system must do more than complete an individual request. It must remain effective as business definitions change, user needs become clearer, and repeated use reveals limitations in its methods. This report presents QwenPaw-Data 2.0, which connects analytical execution with the maintenance and improvement of its supporting knowledge, methods, and capabilities. We first examine the foundations and challenges of data agents, derive a system-level design response, and position it against related work. The subsequent sections describe its architecture and mechanisms, report end-to-end benchmark results, and propose controlled comparisons for validating task-informed changes and cross-task reuse.

\subsection{Data Agents: Foundations, Prior Work, and Challenges}
\label{sec:data-agent-foundations}

Large language models (LLMs) can interpret requests and reason about steps that are not fully specified in advance. An \emph{agent} uses a model to guide a sequence of actions: it invokes tools, observes results, and uses those observations to decide what to do next. A \emph{harness} supports this process by supplying context, exposing tools, coordinating execution, and maintaining state. The agent makes model-guided decisions within the facilities and constraints provided by the harness.

General-purpose agents apply this arrangement to tasks such as information retrieval and document processing. Coding agents, including Codex and Claude Code, specialize it for software development~\cite{openai_codex,anthropic_claude_code}. Their harnesses expose repositories, terminals, and test tools, allowing agents to inspect code, make changes, and use execution results to guide further work. This illustrates the role of the harness: the same action-and-observation loop can support different activities depending on the context, tools, and feedback made available to it.

\subsubsection{Data Agents and Data Harnesses for Enterprise Analytics}
\label{sec:data-harness-background}

Enterprise analytics requires a specialization of this loop. A \emph{data agent} retrieves and transforms data, interprets intermediate findings, and adjusts its investigation as evidence accumulates. Its objective is to answer a business question with a conclusion supported by data and appropriate reasoning, extending beyond the generation of an executable query.

The corresponding \emph{data harness} must provide business definitions, data mappings, and analytical methods during execution. A query may run successfully while applying an inappropriate metric definition or selecting the wrong population. Even a correctly computed result may not justify the conclusion drawn from it. Business semantics establish what is being measured, while analytical methods determine how evidence should be examined and what can reasonably be inferred. The harness must support both and preserve the connection between conclusions, data, and computations.

Existing systems develop these facilities in different ways. Microsoft Fabric Data Agent, Snowflake Cortex Analyst, and Databricks Genie connect natural-language questions to curated sources and semantic definitions~\cite{microsoft_fabric_data_agent,snowflake_cortex_analyst,databricks_genie}. BigQuery and Looker conversational interfaces likewise use configured data and semantic context~\cite{google_bigquery_conversational_analytics,google_looker_conversational_analytics}. Anthropic's self-service analytics deployment illustrates how a general-purpose execution framework can be adapted through organizational data, business context, analytical skills, and validation~\cite{anthropic_self_service_analytics}. BI assistants introduce interactive exploration and revision~\cite{alibaba_quickbi_smartq,aws_quicksight_generative_bi}, while EvoOntology investigates task-informed maintenance of semantic knowledge~\cite{chong2026evoontology}. These developments establish complementary foundations for enterprise analysis. Our prior work examined how business facts, analytical methods, and execution could be coordinated while remaining separately maintainable.

\subsubsection{Our Prior Work: QwenPaw-Data 1.0}
\label{sec:qwenpaw-prior-work}

QwenPaw-Data 1.0 organized enterprise analytics around the separation and coordination of business facts, methods, and execution~\cite{zeng2026qwenpawdata}. It supported metric monitoring, periodic reporting, anomaly diagnosis, trend and growth analysis, and user insights. Across these tasks, the central requirement was to apply an appropriate analytical method to data interpreted according to the relevant business definitions.

Its semantic foundation connected business concepts and metric definitions to physical data. The analytical method library packaged workflows and quality requirements as reusable skills. The controlled execution environment coordinated tools and subagents, executed data operations, and maintained task state and analytical artifacts. This separation allowed business definitions to be revised without reconstructing entire workflows and methods to be reused where their assumptions remained applicable. The architecture is described in detail in our prior report~\cite{zeng2026qwenpawdata}.

QwenPaw-Data 1.0 also explored using task records and user feedback to update analytical assets. Thus, the starting point for 2.0 is not an agent with no memory or reuse, but an existing foundation for end-to-end analysis and asset maintenance. The further question is how that foundation can support sustained enterprise use, including changes that affect the methods and execution capabilities shared across tasks.

\subsubsection{Challenges of Sustained Enterprise Use}
\label{sec:sustained-use-challenges}

Recurring enterprise work introduces requirements that extend beyond the success of a single analysis. A monthly revenue review, for example, must retain its business meaning across reporting periods, serve the different decisions of finance and operations teams, and avoid repeating previously identified analytical errors. The work recurs, but its data, users, and analytical requirements can change.

Current data agents can produce useful results when supplied with appropriate context and methods; some also retain feedback or revise reusable assets. Sustained use raises the additional question of how such support remains applicable over time. Three challenges are especially important.

\noindent\emph{Changing enterprise data and business semantics.}\enspace Sources, schemas, processing pipelines, and business rules can change independently of data values. A revenue source may move from an order table to a settlement table, or refunds may be assigned to a different reporting period. A previously valid query may still execute while no longer implementing the applicable definition. The system must maintain the connection between business meaning and physical data and identify mappings or results that require reassessment.

\noindent\emph{Diverse users and progressively clarified intent.}\enspace Current definitions do not fully specify what a user needs to learn. A finance user investigating a revenue decline may focus on net revenue and refunds, while an operations user may examine channel conversion. Additional requirements may emerge as either user reviews findings. The system must combine shared definitions with user-specific context and current task requirements, keeping these distinct as the goal is clarified.

\noindent\emph{Limitations of existing analytical methods and execution capabilities.}\enspace Correct data interpretation and a clear objective do not ensure that the available methods are adequate. An analysis may attribute lower aggregate conversion to declining conversion within channels when the change actually reflects a shift in channel mix. Correcting that report addresses the immediate error; preventing recurrence may require revising a reusable method and assessing its effects on other tasks. Some limitations therefore require changes to the harness, not only adjustments to the current investigation.

These challenges lead to the following design question:

\emph{How can a data agent maintain analytical grounding as enterprise data and semantics change, resolve users' progressively clarified intent, and use task evidence and feedback to improve reusable methods and execution capabilities?}

Answering this question requires distinguishing changes to semantic knowledge, adjustments to user intent, and limitations of the harness. Evidence for making that distinction often emerges during analysis itself. We therefore examine how analytical interaction connects the current task to subsequent work.

\subsection{From a Data Agent to an Agentic Data System}
\label{sec:agentic-system-transition}

The challenges concern three interdependent elements: \emph{users}, the \emph{data harness}, and \emph{enterprise data}. Examining their interaction reveals how goals, operations, and evidence shape one another, and how an analysis generates experience relevant to later tasks. This provides the basis for deciding what the system should manage beyond its immediate execution process.

\begin{figure}[htbp]
  \centering
  \includegraphics[width=\linewidth]{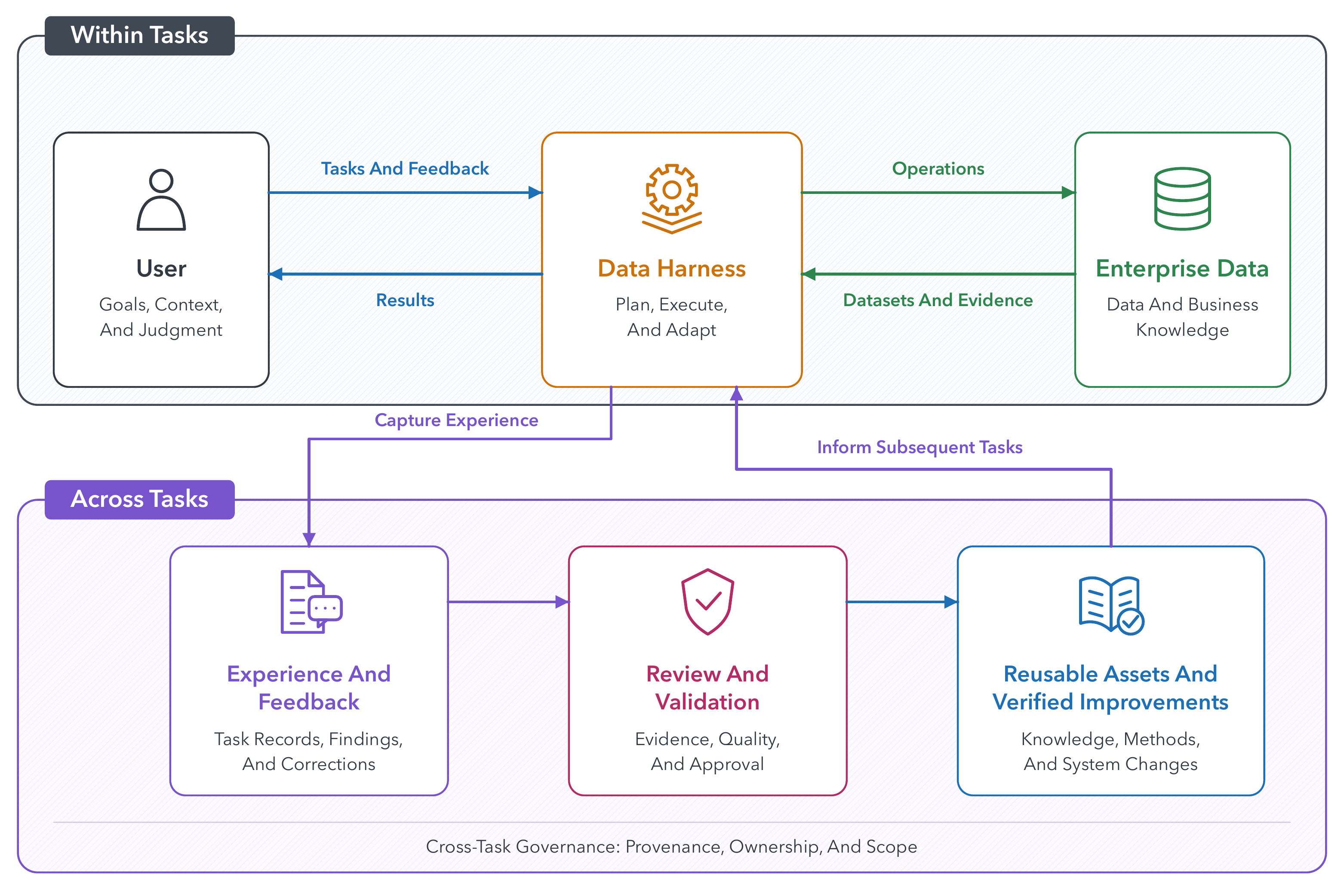}
  \caption{Analytical interaction produces results for the current task and experience that can inform governed reuse and improvement across tasks.}
  \label{fig:interaction}
\end{figure}

\subsubsection{Enterprise Analytics: Interaction, Experience, and Reuse}
\label{sec:interaction-experience-reuse}

Enterprise analytics is an \emph{ongoing interaction among users, the data harness, and enterprise data}, rather than a fixed ``question $\rightarrow$ query $\rightarrow$ answer'' sequence. In Figure~\ref{fig:interaction}, users contribute goals, context, and judgment; the harness supplies the facilities through which the agent performs data operations; and those operations yield datasets and findings that inform subsequent decisions. Users may refine their questions as evidence emerges, changing which data and methods are relevant. The investigation develops through successive adjustments to goals, evidence, and operations.

This interaction produces more than a task result. A confirmed clarification can refine a business interpretation or user convention; an effective investigation can reveal a reusable workflow; and recurring failures can expose a limitation in the harness. Findings may deepen users' business understanding, while their judgments and corrections help establish what the system should retain or revise. Experience therefore links analytical work across tasks.

Its relevance beyond the originating task must nevertheless be established. A temporary choice is not automatically a reusable convention, and a successful correction does not necessarily justify a shared system change. The system must distinguish immediate task adjustments, reusable assets, and proposed capability updates. This responsibility extends the focus from conducting an analysis to maintaining the conditions under which future analyses can succeed.

\subsubsection{QwenPaw-Data 2.0 as an Agentic Data System}
\label{sec:qwenpaw-agentic-system}

This view motivates a broader system responsibility. QwenPaw-Data 2.0 builds on the execution and asset-maintenance foundations of 1.0 by connecting enterprise semantics, user-specific context, reusable methods, and the harness within a \emph{manageable and evolvable agentic data system}. The extension is from maintaining analytical assets to organizing how experience can improve both those assets and the capabilities that use them.

\emph{Manageability} requires analytical behavior and its supporting assets to be inspectable and subject to appropriate control. Decisions and conclusions should retain their evidential basis, and temporary task state should remain distinct from reusable knowledge and methods. Provenance and scope establish where an asset applies; ownership and review boundaries determine who may confirm or change it. These distinctions allow users and administrators to govern the system without treating a task-specific choice as a lasting rule.

\emph{Evolvability} requires experience to inform improvements beyond the current task. Findings, clarifications, and corrections can motivate revisions to knowledge, methods, or execution capabilities. The system needs a path from these observations to candidate changes, evidence of their benefit, and adoption within the intended scope. Maintaining a history of feedback is useful, but evolution additionally requires determining what should change and whether the revision improves subsequent work.

The objectives reinforce one another: manageability provides the evidence and boundaries needed to assess change, while evolvability gives experience a role in improving future behavior. The broader system-level improvement framework is developed in stages; the requirements below specify how changes should be assessed and governed, without assuming that every step is autonomous. We next derive principles for meeting these objectives and relate them to the enterprise challenges.

\subsection{QwenPaw-Data 2.0: Design Principles and System Capabilities}
\label{sec:principles}

The preceding discussion follows an element-oriented line. The challenges in Section~\ref{sec:sustained-use-challenges} identify what users, the harness, and enterprise data require of the system, while Section~\ref{sec:interaction-experience-reuse} explains how their interaction produces results and experience. Manageability and evolvability establish the objectives for organizing that interaction and its longer-term effects.

To derive principles for meeting these objectives, we need a complementary view of how analytical work unfolds. Identifying the elements tells us where requirements arise, but not how their interaction should be organized during and beyond a task. We therefore examine the same interaction under progressively broader conditions: first a task whose goal is treated as given, then a task in which that assumption is relaxed and the goal is clarified through interaction, and finally collaboration across tasks. The elements remain the same; the design question changes as we allow goal clarification and extend the scope beyond one analysis. The two views serve complementary purposes: \emph{one identifies the domains in which the system must adapt, while the other reveals the requirements for carrying out and improving analytical work}. The resulting principles concern how the elements work together, not separate prescriptions for each element.

\subsubsection{Design Perspectives and Principles}
\label{sec:design-perspectives}

With a given goal, the first requirement is to ground operations and conclusions in data and evidence. Allowing goal clarification adds the need to align those operations with what the user actually wants to learn. Considering subsequent tasks introduces the further requirement to determine which experience should be reused or incorporated as a change. These requirements accumulate as assumptions are relaxed and the scope is extended, motivating the \emph{data-native}, \emph{intent resolution}, and \emph{human--harness co-evolution} principles.

\noindent\emph{A task with a given goal: the data-native principle.}\enspace Treating the objective as sufficiently specified lets us examine how enterprise data is used to pursue it. Source data and intermediate results provide inputs to computation and evidence for further investigation. The data-native principle requires explicit data objects and traceable transformations, retaining operation inputs, execution state, and outputs. This makes conclusions traceable to their supporting computations and allows findings to guide subsequent operations. Traceability enables inspection; it does not establish that a business definition is applicable or that an inference is justified. Those judgments also require semantic and analytical checks. Section~\ref{sec:problem-formulation} develops the corresponding requirements.

\noindent\emph{A task with a progressively clarified goal: the intent resolution principle.}\enspace Once the goal is no longer assumed to be fully given, analysis must accommodate requirements that emerge as users inspect findings. The intent resolution principle requires enterprise, user, and task context to jointly guide definitions, methods, and operations. Clarification and review maintain alignment between intent and action: evidence helps users refine their goals, while those refinements guide interpretation and further investigation. Keeping shared definitions, durable user conventions, and temporary requirements distinct makes this alignment inspectable and prevents earlier choices from overriding the current task. Section~\ref{sec:problem-formulation} elaborates this principle.

\noindent\emph{Collaboration across tasks: the human--harness co-evolution principle.}\enspace Repeated analyses can refine users' business understanding and judgment while exposing reusable knowledge, effective methods, and harness limitations. The human--harness co-evolution principle requires experience from this collaboration to inform subsequent work through scoped reuse and assessed changes. The human side concerns learning from findings and refining interpretations and questions; the harness side concerns maintaining useful knowledge and improving analytical capabilities. A task correction can motivate a candidate update, but its wider benefit must be established before adoption. Section~\ref{sec:problem-formulation} develops these requirements.

These are cumulative design perspectives, not execution stages. Their joint requirement is that analysis remain evidence-grounded and aligned with user intent while allowing experience to support governed improvement. The next subsection explains how this requirement takes concrete form in the three challenge domains.

\begin{figure}[htbp]
  \centering
  \includegraphics[width=\linewidth]{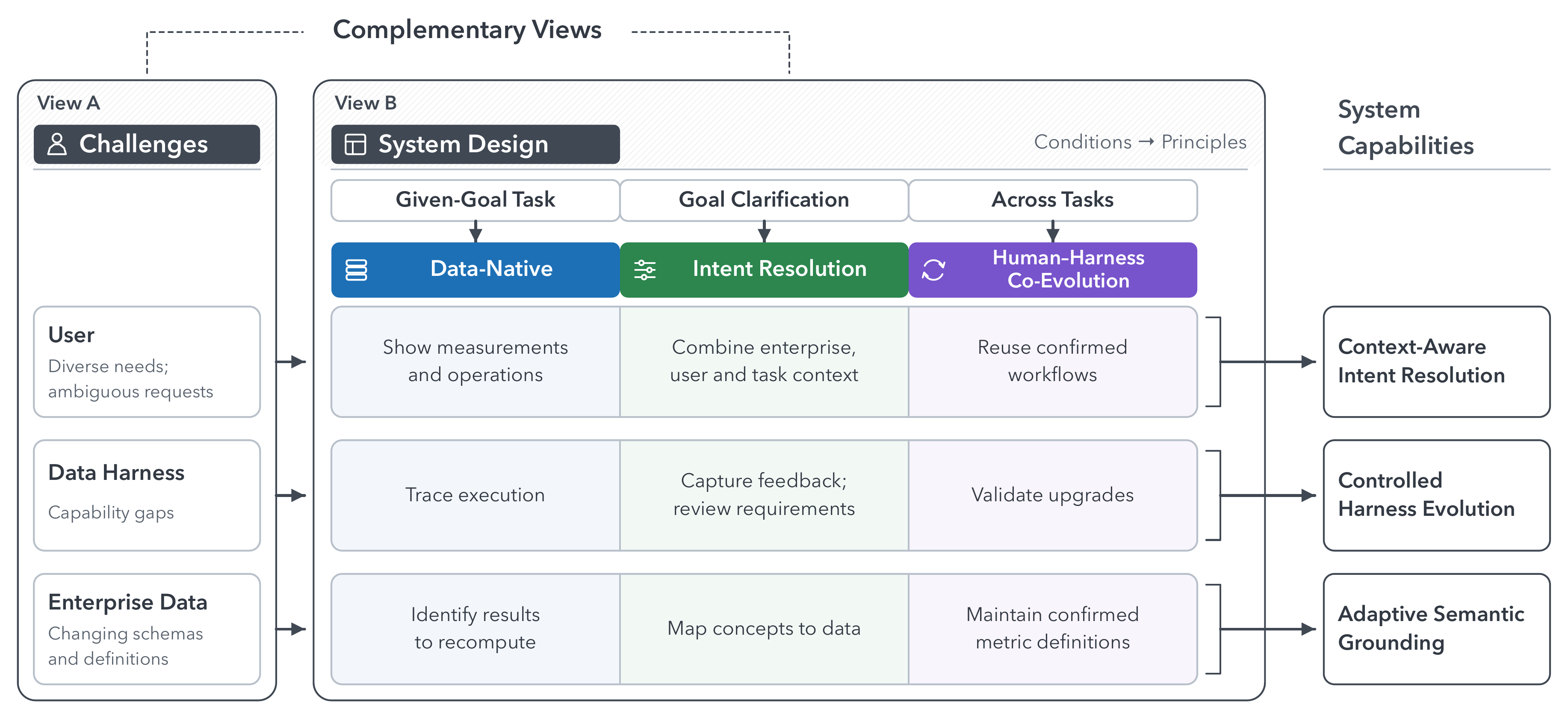}
  \caption{Complementary challenge- and design-oriented views of QwenPaw-Data 2.0. Rows identify challenge domains, columns organize design requirements, and their nine intersections specify mechanisms that jointly support each system capability.}
  \label{fig:principles-capabilities}
\end{figure}

\subsubsection{From Design Principles to System Capabilities}
\label{sec:system-capabilities}

Returning to the element-oriented view makes the purpose of each capability explicit. Diverse and progressively clarified user needs call for \emph{context-aware intent resolution}; gaps in analytical methods and execution call for \emph{controlled harness evolution}; and changing data and business definitions call for \emph{adaptive semantic grounding}. Figure~\ref{fig:principles-capabilities} decomposes each response according to the three principles. Reading across a row shows the mechanisms that jointly support a capability; reading down a column shows how one principle contributes across the domains.

\noindent\emph{Context-aware intent resolution.}\enspace The user challenge is to connect different and evolving analytical needs to appropriate definitions, methods, and outputs. This requires understanding that can be refined through findings and clarification, rather than fixed by the initial request.

The user row brings together three mechanisms. Data-native operation records show what was measured and how, linking findings to their inputs and computations so that users can inspect their basis. Intent resolution combines shared enterprise definitions, user background and conventions, and current task requirements while maintaining their distinct scope. Co-evolution supports reuse of confirmed workflows that capture analytical procedures and decision rules. These methods are maintained separately from business definitions, but reuse depends on their assumptions and the current task requirements. These mechanisms connect clarification during an analysis with reuse of confirmed understanding across tasks, supporting continuity without substituting past choices for present intent.

\noindent\emph{Controlled harness evolution.}\enspace The data harness challenge concerns limitations that cannot be resolved by clarifying a question or adjusting a single investigation. Addressing them requires a path from evidence of an unmet need to an assessed change in reusable methods or execution capabilities.

The data harness row connects diagnosis, requirement assessment, and upgrade validation. Execution traces retain operation dependencies, state, and links to artifacts, providing evidence for locating failures and capability gaps. User feedback and requirement review establish what remains unmet and what a proposed improvement should achieve. A review process separate from analytical execution assesses requirement fulfillment alongside business definitions and supporting evidence; its findings inform diagnosis rather than authorizing an upgrade. Candidate changes require comparative evaluation of benefits and regression risks, appropriate review, and versioning and rollback support. This separates evidence that a problem exists from evidence that a particular revision improves the system.

\noindent\emph{Adaptive semantic grounding.}\enspace The enterprise data challenge is to preserve the connection between business meaning and computation as sources, schemas, and definitions change. A query that continues to execute may no longer express the intended metric. Grounding must therefore be maintained and reassessed over time.

The enterprise data row combines dependency-aware reassessment, concept-to-data mapping, and semantic maintenance. Data-native records expose the dependencies needed to identify results for recomputation or review. An ontology-based semantic foundation connects business entities, events, and relationships to computational definitions and physical sources, supporting interpretation of the current question. Confirmed metric definitions are maintained with their provenance and applicable scope, while metadata refresh updates structural information. Reviewed semantic changes can then inform revised mappings and reassessment of affected analyses without promoting unconfirmed interpretations into shared rules.

The capabilities give the same interaction three complementary forms of support: alignment with users, improvement of the harness, and maintenance of enterprise meaning. We now examine how this integrated response relates to the responsibilities emphasized in existing systems.

\subsection{Comparison with Existing Work}
\label{sec:comparison}

The preceding analysis motivates a coordinated response to challenges that arise during and across tasks. To position QwenPaw-Data 2.0, we compare four categories that address complementary parts of this response: general-purpose and coding agents provide flexible execution; BI analytics platforms support semantic interpretation and interactive exploration; self-evolving ontologies study task-informed knowledge adaptation; and enterprise data analytics agents offer the closest comparison in application scope. The categories describe primary responsibilities, not mutually exclusive product classes. QwenPaw-Data 1.0 provides an additional reference for the extension from asset maintenance to system-level improvement.

The comparison dimensions follow from these responsibilities and the design principles. \emph{Primary focus} identifies the work a system organizes. \emph{Context and grounding} examines the basis for interpreting questions and data, including enterprise definitions and user and task context. \emph{Updates and validation} examines what experience can change and how revisions are assessed. These dimensions help distinguish flexible execution from business-grounded analysis, interactive clarification from durable user alignment, and asset updates from validated capability improvement.

Table~\ref{tab:qwenpaw-feature-comparison} summarizes the cited system emphases alongside the design response of QwenPaw-Data 2.0. Its final column identifies further requirements associated with each emphasis. An unlisted facility is not evidence of its absence, and a design requirement is not evidence of implementation maturity; the comparison concerns system organization, not an exhaustive feature audit or performance ranking.

\begin{table*}[t]
  \centering
  \caption{System emphases and further requirements for sustained enterprise analytics. The final column identifies requirements beyond the listed emphasis, not confirmed feature absences; the 2.0 row gives the integrated design response.}
  \label{tab:qwenpaw-feature-comparison}
  \small
  \setlength{\tabcolsep}{3pt}
  \renewcommand{\arraystretch}{1.20}
  \begin{tabularx}{\textwidth}{
    @{}
    >{\hsize=1.4\hsize\linewidth=\hsize\raggedright\arraybackslash}X
    >{\hsize=.65\hsize\linewidth=\hsize\raggedright\arraybackslash}X
    >{\hsize=.9\hsize\linewidth=\hsize\raggedright\arraybackslash}X
    >{\hsize=1.0\hsize\linewidth=\hsize\raggedright\arraybackslash}X
    >{\hsize=1.05\hsize\linewidth=\hsize\raggedright\arraybackslash}X
    @{}
  }
    \hline
    \rowcolor[gray]{0.94}
    \textbf{Category / Systems} &
    \textbf{Primary Focus} &
    \textbf{Context / Grounding} &
    \textbf{Updates / Validation} &
    \textbf{Further Requirement / Response} \\
    \hline
    \emph{General-purpose / coding}\newline
    Codex~\cite{openai_codex}; Claude Code~\cite{anthropic_claude_code}; Gemini CLI~\cite{google_gemini_cli} &
    Task / code execution &
    Project knowledge, memory and skills &
    Memory and skill updates &
    Business-grounded, traceable analysis \\
    \hline
    \emph{BI analytics}\newline
    Quick BI Smart Q~\cite{alibaba_quickbi_smartq}; QuickSight~\cite{aws_quicksight_generative_bi}; Tableau Agent~\cite{salesforce_tableau_agent}; Power BI Copilot~\cite{microsoft_powerbi_copilot}; Looker agents~\cite{google_looker_conversational_analytics} &
    Exploration / BI authoring &
    BI semantic models and instructions &
    Author-managed model / instruction updates &
    User alignment and scoped cross-task reuse \\
    \hline
    \emph{Self-evolving ontologies}\newline
    EvoOntology~\cite{chong2026evoontology} &
    Ontology adaptation &
    Task-informed ontology &
    Ontology revisions; paired-task evaluation &
    Validated method and execution updates \\
    \hline
    \emph{Enterprise data analytics}\newline
    Microsoft Fabric Data Agent~\cite{microsoft_fabric_data_agent}; Databricks Genie~\cite{databricks_genie}; Snowflake Cortex Agents~\cite{snowflake_cortex_agents}; BigQuery agents~\cite{google_bigquery_conversational_analytics} &
    Data Q\&A / investigation &
    Semantic models; ontology, memory or skills in some systems &
    Author-managed / assisted context and configuration updates &
    Task-informed, validated harness improvement \\
    \cline{1-5}
    QwenPaw-Data 1.0~\cite{zeng2026qwenpawdata} &
    End-to-end analytics &
    Business semantics, methods and feedback &
    Semantic and method asset maintenance &
    Governed system-level improvement \\
    \cline{1-5}
    \rowcolor{QwenPawHighlight}
    \textbf{QwenPaw-Data 2.0} &
    End-to-end analytics &
    Ontology; distinct enterprise, user and task context &
    Asset and harness updates; evaluation, review, versioning and rollback required &
    \emph{Integrated:} adaptive semantic grounding, context-aware intent resolution and controlled harness evolution \\
    \hline
  \end{tabularx}
\end{table*}

\noindent\emph{General-purpose and coding agents.}\enspace Codex, Claude Code, and Gemini CLI provide reusable execution facilities supported by project knowledge, memory, and skills~\citep{openai_codex,anthropic_claude_code,google_gemini_cli}. Anthropic's analytics deployment shows how this foundation can be specialized for enterprise work~\citep{anthropic_self_service_analytics}. The additional responsibility arising from the enterprise-data challenge is to connect executable operations to applicable business definitions and analytical evidence. QwenPaw-Data 2.0 makes this connection explicit through ontology-based grounding, data objects, and traceable transformations. Its emphasis is on organizing flexible execution around the business meaning of the analysis.

\noindent\emph{BI analytics platforms.}\enspace Quick BI, QuickSight, Tableau, Power BI, and Looker combine semantic models with natural-language exploration, authoring, and user-directed revision~\citep{alibaba_quickbi_smartq,aws_quicksight_generative_bi,salesforce_tableau_agent,microsoft_powerbi_copilot,google_looker_conversational_analytics}. These facilities support business consistency and interaction. The further user-alignment requirement is to distinguish shared semantics, durable personal conventions, and emerging task requirements, and determine what experience should carry forward. QwenPaw-Data 2.0 connects evidence-informed clarification with scoped reuse of confirmed context and workflows, giving interactions a role in both the current analysis and subsequent collaboration.

\noindent\emph{Self-evolving ontologies.}\enspace EvoOntology revises business knowledge using downstream task evidence and evaluates ontology changes through paired tasks~\citep{chong2026evoontology}. This addresses semantic adaptation, but an ontology-focused update does not necessarily repair an unsuitable analytical method or an execution limitation. QwenPaw-Data 2.0 broadens the improvement targets to user-specific assets, reusable methods, and harness capabilities. The improvement framework also calls for evaluating the procedures that generate and revise assets on independent tasks, to assess whether benefits transfer beyond the originating analysis. The distinction lies in the scope of improvement and the assessment required for reuse and adoption.

\noindent\emph{Enterprise data analytics agents.}\enspace Microsoft Fabric Data Agent, Databricks Genie, Snowflake Cortex Agents, and BigQuery agents connect natural-language requests to enterprise sources, semantic models, and analytical tools~\citep{microsoft_fabric_data_agent,databricks_genie,snowflake_cortex_agents,google_bigquery_conversational_analytics}. Some also incorporate ontologies, memory, or skills, with author-managed or assisted context and configuration updates. The further harness requirement is to relate observed failures and unmet needs to candidate changes in methods or execution and assess their effects beyond the current task. QwenPaw-Data 2.0 treats this path as a system-level responsibility. Execution evidence and feedback establish improvement objectives, while comparative evaluation and controlled adoption determine whether a revision should affect future work.

\noindent\emph{Relationship to QwenPaw-Data 1.0.}\enspace Version 1.0 already combined enterprise knowledge, analytical methods, and feedback for end-to-end analysis and asset maintenance~\citep{zeng2026qwenpawdata}. Version 2.0 extends the responsibility to the shared system capabilities that use those assets. It connects diagnosis, candidate revision, evaluation, and adoption while distinguishing immediate task adjustments from reusable experience and lasting changes. The extension concerns the scope and governance of improvement, not the first introduction of memory or reuse.

The comparison highlights the integration of \emph{adaptive semantic grounding}, \emph{context-aware intent resolution}, and \emph{controlled harness evolution}. This organization is intended to maintain business grounding, preserve user alignment, and address capability gap as enterprise conditions change. Its defining contribution is the connection between evidence-driven adaptation within tasks and governed improvement across tasks. End-to-end benchmark performance is evaluated separately, as summarized below.

\subsection{Our Contributions and Organization}
\label{sec:contributions}

Building on the preceding analysis and comparison, this report makes three contributions, connecting a challenge-driven design framework, an integrated agentic data system, and strong empirical results across complementary analytical tasks.

\begin{itemize}
  \item \textbf{A challenge-driven design framework for agentic data systems.} We connect the interdependent challenges of enterprise data, users, and the harness to analytical work under progressively broader conditions: a task with a given goal, a task whose requirements develop through interaction, and collaboration across tasks. This yields the \emph{data-native}, \emph{intent resolution}, and \emph{human--harness co-evolution} principles, establishing requirements for manageable and evolvable analytics. The framework relates these principles to adaptive semantic grounding, context-aware intent resolution, and controlled harness evolution, providing a coherent basis for organizing both current-task analysis and subsequent improvement.

  \item \textbf{QwenPaw-Data 2.0: integrated analysis and governed improvement.} Building on 1.0, we develop a \emph{manageable and evolvable agentic data system} that connects enterprise semantics, scoped user context, professional methods, and analytical execution. The ontology-based databridge links business meaning to computational definitions and physical data. The execution support framework combines reusable methods in skill-hub, traceable and stateful execution in host, and independent requirement assessment in self-judge. Beyond the current task, a proposed improvement framework brings RSI diagnosis and candidate refinement together with shared infrastructure for evaluation, review, versioning, and scoped release. This extends asset maintenance toward improvement of shared analytical capabilities while keeping business facts distinct from methods, temporary requirements from reusable context, and task corrections from validated updates.

  \item \textbf{Leading multi-benchmark results and measured gains from experience reuse.} QwenPaw-Data achieves \textbf{90.33\%} general-track pass@1 on UCB DataAgentBench, leading the reported closed-weight comparison, and \textbf{82.01\%} with Qwen3.8-Max, leading the reported open-weight comparison. On BIRD-INTERACT, it ranks \textbf{first overall on Lite} and \textbf{second overall on Full}, while leading systems using models developed in China on Full. With retained foundation model (Qwen3.7-Max), experience reuse raises MIT KramaBench from 68.32 to \textbf{76.82}, an \textbf{8.50-point gain} and the highest system score in the reported comparison, surpassing the human expert reference of 76.75 points. On DAComp-DA, the base system scores \textbf{62.38\%}, exceeding the strongest reported baseline by \textbf{11.54 percentage points}, and reuse further improves it to \textbf{63.16\%}~\citep{qwenpawrepo,dabsubmissions,birdinteract,birdleaderboard,kramabench,dacomp}. On DataSpace, experience reuse raises task accuracy from \textbf{92.44\%} to \textbf{93.90\%} with Qwen4-Max unchanged, a \textbf{1.46-percentage-point gain}; it ranks \textbf{first}, \textbf{0.49 percentage points} ahead of AskRUI~\citep{dataspace,dataspaceleaderboard}. These results establish strong performance across data question answering, interaction, multi-stage processing, verifiable workspace analytics, and report delivery, together with benefits from experience reuse in the evaluated settings. Validation of the complete governed-update framework remains distinct from these results.
\end{itemize}

The remainder of the report develops these contributions in sequence. Section~\ref{sec:architecture} formulates the analytical problem, introduces the overall architecture, and illustrates component collaboration through an end-to-end walkthrough. Section~\ref{sec:databridge} presents the ontology-based semantic foundation, including evidence-grounded construction, task-driven exploration, and scoped maintenance. Section~\ref{sec:host} describes methodological support, continuous execution, user interaction, and independent assessment through skill-hub, host, and self-judge. Section~\ref{sec:rsi} develops the improvement loop across tasks, connecting the three RSI paths to shared evidence, evaluation, and adoption infrastructure. Section~\ref{sec:evaluation} reports results on five public benchmarks, examines experience-reuse gains, and relates the findings to the system's capabilities. Finally, Section~\ref{sec:conclusion} concludes the report and discusses trajectory-grounded evaluation environments, longitudinal harness evolution, and extension to data engineering.

\section{System Overview}
\label{sec:architecture}

The introduction establishes why sustained enterprise analytics requires coordinated support for semantic grounding, user alignment, and harness improvement. We now describe how QwenPaw-Data 2.0 organizes these responsibilities within a system. We first formulate analytical tasks and the distinction between adaptation during a task and updates carried into subsequent works. We then introduce the overall architecture and follow a step-by-step walkthrough, connecting the formulation to the collaboration among system components.

\subsection{Problem Formulation}
\label{sec:problem-formulation}

An enterprise analytical task begins with a user's request, but its requirements (\ie, user intention) may gradually become clearer as data is examined and findings are reviewed. The system must support both producing an evidence-grounded result and determining whether experience from that task warrants changes for future work. We formalize these responsibilities at two timescales: analytical steps within a task and governed updates across tasks.

\noindent\emph{Tasks, environment, and harness.}\enspace Let $t=1,2,\ldots$ index analytical tasks, not elapsed time. We use $\mathcal P_t$ to denote the \emph{initial problem instance} posed by the $t$-th task, with $P$ standing for problem:
\[
\mathcal P_t=(u_t,I_t,\mathcal E_t),
\qquad
\mathcal E_t=(\mathcal D_t^{\mathrm{src}},\mathcal B_t).
\]
The tuple specifies whose question is being addressed, what was initially requested, and the enterprise resources in which the answer must be grounded. Here, $u_t$ identifies the user and its applicable workspace, $I_t$ is the initial natural-language request, and $\mathcal E_t$ is the enterprise environment. The environment $\mathcal E_t$ includes source data $\mathcal D_t^{\mathrm{src}}$ and relevant business definitions, rules, and documentation $\mathcal B_t$. These resources may change between tasks, and their availability does not imply that all relevant information is known to the agent at the outset. Thus, $\mathcal P_t$ describes the problem presented to the system; it is not the evolving state of the investigation or a fully resolved statement of user intent.

Let $\mathcal H_t$ denote the harness version supporting the $t$-th task. It comprises maintained semantic knowledge and data mappings, user- or workspace-specific context, reusable methods, and tools and execution support. The agent selects actions using these facilities. The environment $\mathcal E_t$ supplies enterprise resources, whereas $\mathcal H_t$ supplies the maintained representations and capabilities used to work with them. This distinction separates changes in source data or business rules from revisions to a mapping, convention, or method. The subscript in $\mathcal H_t$ identifies the task being served, not a revision number; several tasks may use the same harness version.

The current-task objective is to produce an output $y_t$ that addresses the requirements clarified through interaction using applicable definitions and supporting evidence. The output may be an answer, report, or other analytical artifact; unresolved requirements and insufficient evidence should remain explicit. Across tasks, the objective is to maintain grounding and user alignment and improve analytical support through assessed changes. These responsibilities correspond to the three capabilities in Section~\ref{sec:system-capabilities}.

\noindent\emph{Within-task state and interaction.}\enspace Within task $t$, let $s=0,1,\ldots$ index analytical steps. We use $x_{t,s}$ to denote the \emph{execution state} of that task at step $s$. Thus, $s$ is a step index, while $x_{t,s}$ is the evolving state:
\[
x_{t,s}=(g_{t,s},D_{t,s},C_{t,s},\tau_{t,s}).
\]
Here, $g_{t,s}$ is the current interpretation of the user's goal and requirements, $D_{t,s}$ is the collection of available data objects, $C_{t,s}$ is the context selected for the next action, and $\tau_{t,s}$ is the observable task record accumulated so far. Data objects include references to accessible source tables and materialized intermediate results. The record retains actions, execution and checking results, dependencies, and artifact references. The problem instance $\mathcal P_t$ specifies the task's starting conditions, while $x_{t,s}$ records the system's current understanding, evidence, and progress. In particular, the evolving goal $g_{t,s}$ is distinct from the initial request $I_t$, as the user intention gradually become clearer as more data and results are observed. 

Let $N_t$ be the number of analytical steps performed in task $t$, so its states are indexed by $s=0,\ldots,N_t$ and its initial state is $x_{t,0}$. For $s=0,\ldots,N_t-1$, the agent selects an action and the system advances the state:
\[
\begin{aligned}
a_{t,s} &= \pi_{\mathcal H_t}(x_{t,s}),\\
x_{t,s+1} &= F_{\mathcal H_t}
\bigl(x_{t,s},a_{t,s},z_{t,s},f_{t,s};\mathcal E_t\bigr).
\end{aligned}
\]
Here, $\pi_{\mathcal H_t}$ is the agent's action-selection policy under harness $\mathcal H_t$, and $F_{\mathcal H_t}$ is the state-transition function. The action $a_{t,s}$ may retrieve context, request clarification, perform a data operation, or initiate a check. Its observed result is $z_{t,s}$, and $f_{t,s}$ denotes user input when available. A logical data operation may require multiple tool calls. Data-processing actions create or revise data objects and retain input--output dependencies; clarification or checking may instead revise requirements or guide the investigation without producing a new dataset. Datasets therefore carry the data state, but not the complete interaction state. This distinction formalizes the interaction described in Section~\ref{sec:interaction-experience-reuse}.

The \emph{data-native principle} requires operations and conclusions to remain linked to explicit data objects and their supporting computations. These links make the analytical path inspectable and help identify results that need reassessment when inputs or definitions change. Traceability supports checking; it does not by itself establish that a definition, method, or conclusion is appropriate.

\noindent\emph{Context and continuing intent resolution.}\enspace The context used at a step is assembled from maintained assets and relevant enterprise resources:
\[
C_{t,s}=\operatorname{Resolve}_{\mathcal H_t}
\bigl(g_{t,s},D_{t,s},\tau_{t,s};u_t,\mathcal E_t\bigr).
\]
Resolution connects the current goal to business meaning, analytical definitions, and physical data. Enterprise knowledge and user-specific context help interpret the question; semantic definitions identify metrics, dimensions, and computational rules; and physical bindings locate sources, tables, columns, joins, and partition constraints. Reusable methods guide operations and checks. These responsibilities need not form a one-pass pipeline: findings, user input, or checking results can prompt further retrieval and revision of an earlier interpretation.

This organization supports the \emph{intent resolution principle} by keeping the initial request, current requirements, and reusable context distinct. Shared definitions, durable user conventions, and temporary choices can guide the same analysis without being treated as interchangeable. At completion, the terminal state is $x_{t,N_t}$ and the final task record is $\tau_t=\tau_{t,N_t}$. The output $y_t$ is delivered with supporting artifacts and evidence referenced by this record. Quality is assessed against the clarified requirements and applicable enterprise definitions, not merely execution success.

\noindent\emph{Experience and governed updates across tasks.}\enspace Let $f_t$ collect the user inputs $f_{t,s}$ received during task $t$. The records $(\tau_t,f_t)$ may reveal a reusable convention, an effective workflow, an outdated mapping, or a limitation in analytical support. They inform a candidate update:
\[
\delta_t=\operatorname{Propose}
\bigl(\tau_t,f_t;\mathcal H_t\bigr).
\]
The harness used for the next task is then determined by an adoption decision:
\[
\mathcal H_{t+1}=
\begin{cases}
\operatorname{Adopt}(\mathcal H_t,\delta_t),
  & \operatorname{Accept}(\delta_t;\mathcal H_t)=1,\\
\mathcal H_t, & \text{otherwise}.
\end{cases}
\]
The candidate $\delta_t$ specifies a proposed change and its intended ownership and scope; it may be empty when no update is warranted. Acceptance represents the evidence and authorization needed for adoption, including appropriate validation, assessment of benefits and regression risks, and applicable confirmation or review boundaries. A user-specific convention and a shared execution change need not undergo the same procedure. Versioning and rollback support make adopted changes traceable and revisable. If no change is accepted, $\mathcal H_{t+1}=\mathcal H_t$, even though the next task's user or environment may differ.

The two transitions serve different purposes: \emph{$x_{t,s}\rightarrow x_{t,s+1}$ advances the current investigation, while $\mathcal H_t\rightarrow\mathcal H_{t+1}$ governs changes available to subsequent tasks.} Findings can refine users' understanding and questions, and their judgments can inform scoped reuse and harness improvement, giving operational meaning to the \emph{human--harness co-evolution principle}. This does not imply an autonomous update after every task. Section~\ref{sec:overall-architecture} explains how the architecture assigns these responsibilities to semantic grounding, execution support, and the cross-task improvement framework.

\subsection{Overall Architecture}
\label{sec:overall-architecture}

\begin{figure}[!t]
  \centering
  \includegraphics[width=\textwidth]{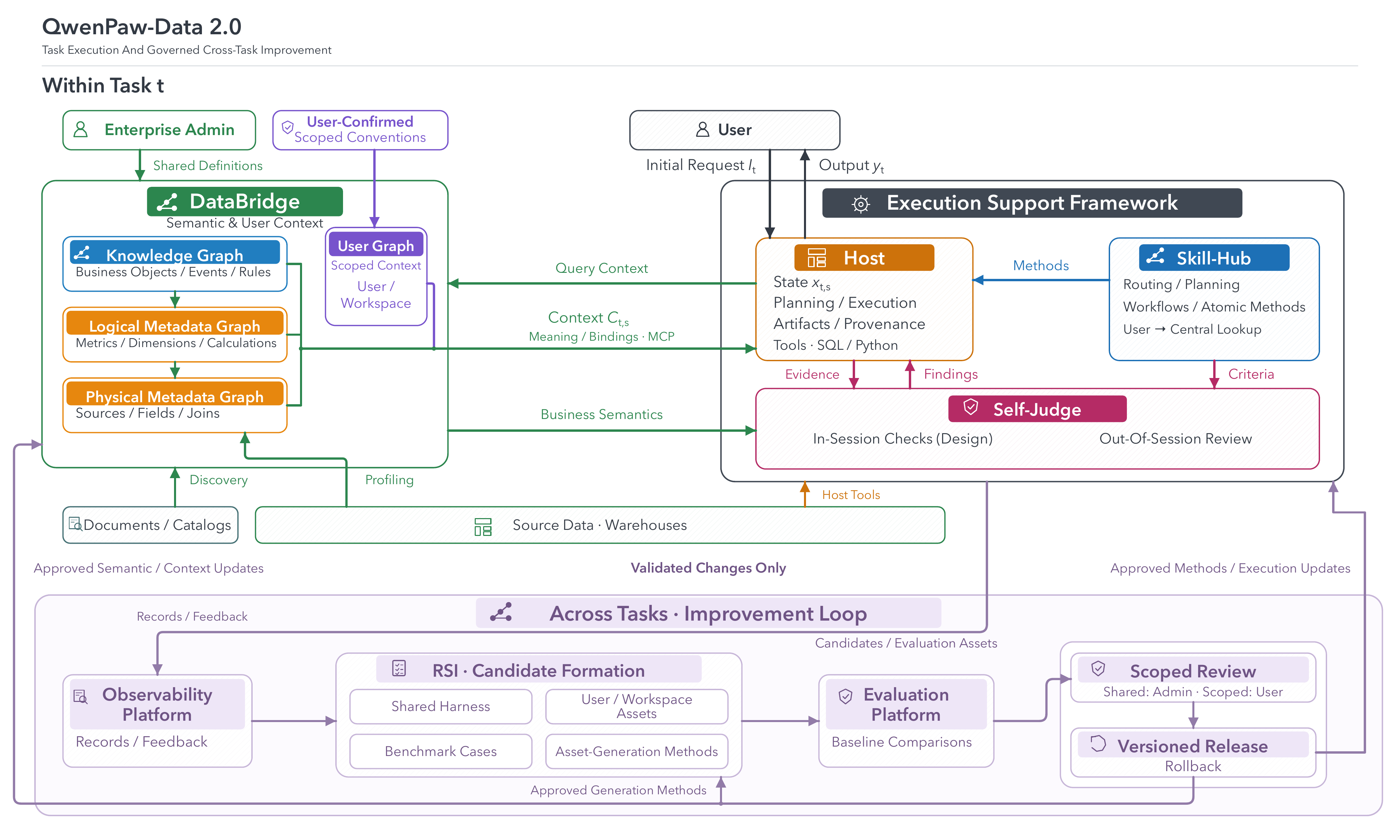}
  \caption{Architecture of QwenPaw-Data 2.0. Within task $t$, DataBridge, the Host, Skill-Hub, and Self-Judge connect semantic grounding, execution, and checking with user interaction. Across tasks, the proposed RSI framework connects evidence and candidates to evaluation, scoped review, and versioned release. Only approved changes return to their owning components; benchmark assets support evaluation. The dashed path carries task records and feedback into the cross-task framework; labelled return paths carry approved updates. Symbols label the initial request $I_t$, output $y_t$, execution state $x_{t,s}$, and selected context $C_{t,s}$, with $s$ the step index.}
  \label{fig:architecture}
\end{figure}

Figure~\ref{fig:architecture} organizes QwenPaw-Data 2.0 around the two timescales introduced in Section~\ref{sec:problem-formulation}. Within task $t$, the system connects the initial user request $I_t$ to business definitions, analytical methods, data operations, and an evidence-grounded output. Across tasks, records and feedback inform changes to the knowledge and capabilities supporting subsequent analyses. The upper part of the figure follows the current investigation; the lower part shows the governed improvement framework. A finding can prompt correction of the current analysis without authorizing a lasting system change.

\FloatBarrier

\noindent\emph{Request entry, semantic grounding, and method selection.}\enspace The user's initial request $I_t$ enters the \emph{host}, the execution runtime that coordinates the plan, tools, task state, and analytical artifacts within the user's tenant and workspace. The host is part of the \emph{execution support framework}, which brings together analytical execution, reusable methods, and independent checking. Before choosing a data operation, it consults \emph{databridge}, the semantic and context service that connects business meaning to computational definitions, physical data structures, and applicable user conventions.

Databridge maintains three linked semantic representations and a scoped user-context graph. The \emph{knowledge graph (KG)} identifies business entities, events, relationships, and rules, with links to documentary evidence. The logical \emph{metadata graph (MG)} expresses metrics, dimensions, and calculations at the required analytical grain; the physical MG identifies their sources, tables, fields, joins, and partition constraints. The \emph{user graph (UG)} associates background, durable preferences, and reporting conventions with the business assets to which they apply. Shared definitions are maintained under enterprise authority, whereas a user-confirmed convention applies within its personal or workspace scope. Through graph tools exposed via the model context protocol (MCP), the host retrieves the definitions, bindings, and scoped context relevant to the next step. These contribute to the step context $C_{t,s}$, where $s$ indexes analytical steps, rather than requiring the entire graph to enter every operation. Section~\ref{sec:databridge} develops databridge's asset construction, publication, and retrieval mechanisms.

The host then consults \emph{skill-hub}, the library of reusable analytical methods and their checking criteria. Skills organize routing, planning, workflows, and atomic data operations. Lookup considers user-specific skills before central shared skills, while current requirements and method assumptions determine applicability. The selected method supplies the procedure; databridge supplies the enterprise-specific definitions and data bindings. This separation supports reuse without embedding every metric implementation or reporting convention in a shared method. Together, the semantic representations and scoped retrieval address changing business meaning and support \emph{adaptive semantic grounding capability} in Section~\ref{sec:system-capabilities}.

\noindent\emph{Execution, independent checking, and user interaction.}\enspace With a grounded plan, the host performs data operations through its tools, including SQL access to data sources and sandboxed Python computation. Databridge supplies metadata and semantic evidence; it does not replace these execution facilities. The host maintains the evolving state $x_{t,s}$, comprising the current requirements, available data objects, selected context, and accumulated task record. Intermediate datasets, charts, and reports retain references to their generating operations and dependencies. A changed population definition can therefore be traced to the extracts and aggregates requiring reassessment, rather than treated as a cosmetic change to the report. This organization implements the \emph{data-native principle} (see Section~\ref{sec:design-perspectives}) by keeping conclusions connected to explicit data objects and computations.

The host supplies plans, execution evidence, and relevant artifacts to \emph{self-judge}, the independent checking and review component. Its design distinguishes in-session checking from out-of-session review. In-session checks evaluate work in a reasoning context separate from execution, using databridge's semantic constraints and skill-hub's methodological criteria. Findings return to the Host and can prompt retrieval, recomputation, or clarification. Out-of-session review reconstructs the agreed requirements and inspects a completed analysis without modifying its original record; corrective work returns to the Host through the applicable confirmation process. Neither kind of check treats successful execution as sufficient evidence of requirement fulfillment, and neither authorizes a shared harness update.

Users can confirm a plan, resolve an ambiguity, or revise requirements after inspecting intermediate findings. The host incorporates this input and returns the output $y_t$ with supporting artifacts and evidence. The initial request $I_t$ is therefore a starting point, not a substitute for clarified requirements. Reused conventions guide analysis within their scope without overriding the current request; a temporary choice does not automatically become a durable rule. Interaction, semantic retrieval, and independent checks can revisit earlier decisions rather than form a one-pass pipeline. This supports the \emph{intent resolution principle} and \emph{context-aware intent resolution capability}. Section~\ref{sec:host} details the execution support framework, including the host, skill-hub, interaction, and checking responsibilities.

\noindent\emph{From task evidence to improvement candidates.}\enspace The \emph{observability platform}, the infrastructure for retaining and inspecting task evidence, collects execution records, checking findings, and user feedback. The final task record $\tau_t$ and collected user inputs $f_t$ inform the \emph{recursive self-improvement (RSI) framework}, a proposed coordination layer for diagnosing unmet needs and organizing candidate changes. It builds on existing tracing, task replay, and experience-extraction facilities. A reporting convention may motivate a scoped context asset; a recurring omission may motivate a method or execution revision. Each proposal identifies its evidence, intended owner, applicability conditions, and affected capabilities.

The RSI design provides four complementary improvement paths: shared harness revisions, user or workspace assets, reusable benchmark cases, and refinements to asset-generation methods. The first two propose changes to reusable knowledge and capabilities. Benchmark construction supplies tasks, data environments, and independently checked reference outcomes for testing them. The fourth path evaluates whether updated profiling or experience-extraction methods produce useful assets on independent tasks. These are not four sequential stages: benchmark cases and experimentally generated assets support evaluation, while validated generation methods can be adopted by the facilities that produce those assets. Section~\ref{sec:rsi} develops the RSI design and its supporting infrastructure in the improvement loop across tasks.

\noindent\emph{Evaluation, scoped review, and release.}\enspace In the proposed cross-task design, the \emph{evaluation platform}, the infrastructure for controlled comparisons, assesses candidates against their baselines, including intended benefits and regression risks. Change candidates and evaluation assets remain separately identifiable so that the same revision can be tested on different task sets. Evaluation evidence supports, but does not replace, an adoption decision within the relevant ownership boundary. Users or workspace owners confirm scoped conventions and methods; enterprise administrators review shared definitions and capabilities. The shared-skill publication design also includes privacy review and extraction of reusable patterns, keeping business-specific definitions and bindings in databridge.

Version management and release control are designed to record the accepted revision, its dependencies, and its adoption scope, with rollback support. Approved semantic and context changes return to databridge, analytical methods to skill-hub, and execution changes to the Host and its supporting facilities. Validated profiling and extraction methods return to their asset-generation facilities; benchmark assets remain available to evaluation. This determines the harness $\mathcal H_{t+1}$ available to the next task: it may differ from $\mathcal H_t$ after an accepted change, or remain unchanged. The task index is not a revision counter, and improvement need not run after every request. These boundaries support \emph{controlled harness evolution capability} without conflating a task correction with a validated upgrade.

The architecture addresses changing schemas and definitions through maintained bindings and dependency-aware reassessment, differing user needs through clarification and scoped reuse, and recurring methodological gaps through evaluated changes. The three principles contribute jointly: traceable data operations make findings inspectable, intent resolution keeps them aligned with current requirements, and \emph{human--harness co-evolution} connects user learning with assessed improvement. Together, these mechanisms support manageability and evolvability. The cross-task framework is developed in stages; the figure specifies responsibilities and control boundaries, not fully autonomous operation. Section~\ref{sec:walkthrough} illustrates the within-task collaboration and distinguishes observed results from a possible improvement continuation.

\subsection{End-to-end Walkthrough}
\label{sec:walkthrough}

\begin{figure}[!t]
  \centering
  \includegraphics[width=\linewidth]{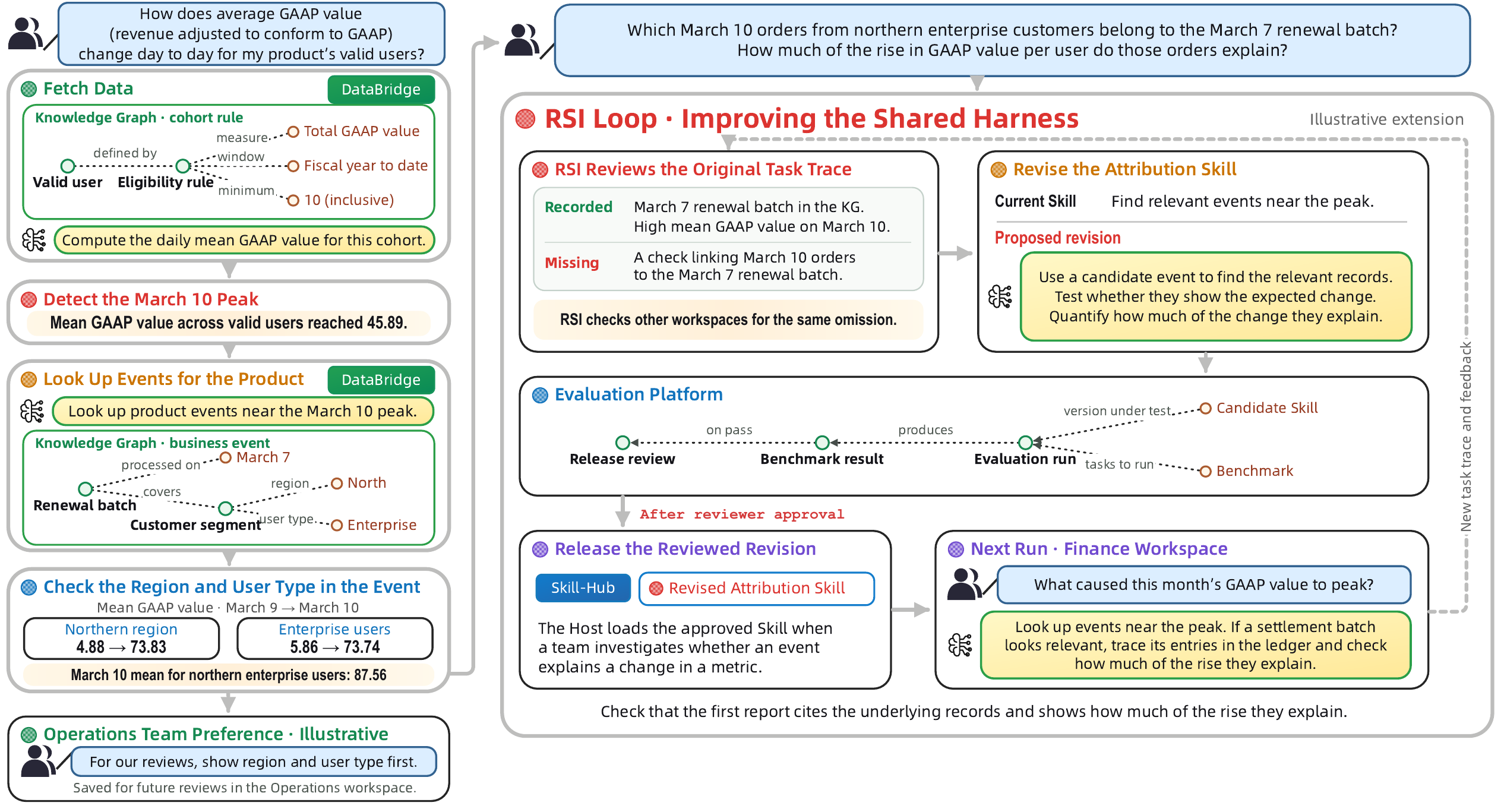}
  \caption{Product-revenue walkthrough and illustrative improvement continuation. The reported March~10 means are 45.89 overall and 87.56 for northern enterprise users. The narrative connects population and metric resolution to daily aggregation, customer breakdowns, an illustrative renewal-batch lead, and user clarification. Current-task investigation and scoped conventions are distinct from a candidate shared-method revision requiring evaluation and review before reuse. The segment means and event lead alone do not establish an order-level contribution.}
  \label{fig:gaap-walkthrough}
\end{figure}

We follow a product-revenue analysis to make the responsibilities in Section~\ref{sec:overall-architecture} concrete. An operations analyst asks about the daily GAAP value of qualifying users and then investigates a March~10 peak. The daily and segment means are reported deployment findings; the March~7 renewal-batch lead and the detailed interaction, checking, and improvement continuation form an illustrative case narrative. Figure~\ref{fig:gaap-walkthrough} summarizes the two parts. Steps~1--6 follow the within-task path in Figure~\ref{fig:architecture}; Steps~7--8 follow the proposed cross-task path. These explanatory stages may each span several analytical steps $s$ and tool calls.

\begin{figure}[!t]
  \centering
  \includegraphics[width=\linewidth]{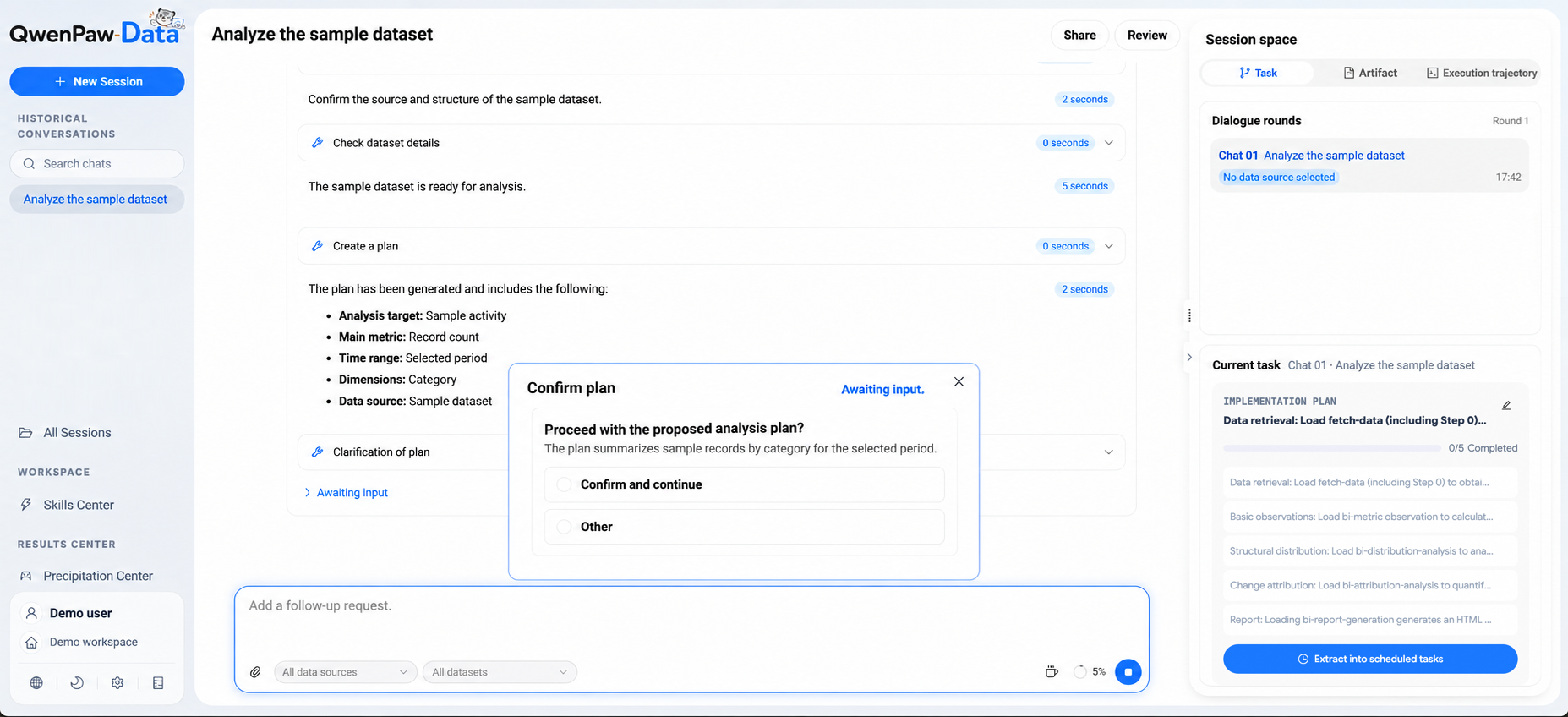}
  \caption{QwenPaw-Data 2.0 interface during a sample-dataset analysis. The analysis conversation, plan-confirmation dialog, and task panel are complementary views of a conversation-driven workflow. Their underlying functions can be invoked through direct user--agent dialogue: users can request analyses, revise plans, confirm actions, and manage tasks without opening or operating the corresponding panels. The agent carries out these operations and updates the interface accordingly.}
  \label{fig:walkthrough-plan-confirmation}
\end{figure}

\noindent\emph{Step 1: Establish the request and an initial plan.}\enspace Consider task $t$ with the initial request $I_t$: ``How is the daily average GAAP value changing for valid users of product X?'' Here, GAAP value is the enterprise's revenue metric; its name does not determine the population or computation. The host records the intended deliverable and develops an initial plan to resolve the definitions, construct a daily series, and investigate a peak if warranted. Preliminary routing can identify the metric-analysis task family, but the method is finalized only after semantic resolution. A material ambiguity in the reporting period or population calls for clarification, not an arbitrary default. Figure~\ref{fig:walkthrough-plan-confirmation} illustrates the analyst's review of the proposed work.

\noindent\emph{Step 2: Resolve definitions and bind the analytical method.}\enspace The host queries databridge through MCP. The KG connects the request to the relevant revenue and product concepts; the logical MG supplies the metric calculation and the case's eligibility rule, a cumulative GAAP value of at least 10 within the fiscal year. The physical MG supplies the corresponding sources, fields, joins, and time constraints. Applicable UG context can guide reporting choices without changing the shared definition. The eligibility period and daily-mean denominator follow the resolved definitions; if they remain unclear, the host returns to the analyst. These decisions contribute to $C_{t,s}$. The host then confirms the applicable workflow in skill-hub and binds its procedure to the definitions and data sources, yielding an executable, reviewable plan.

\noindent\emph{Step 3: Construct the qualifying population and daily series.}\enspace The Host uses its SQL tools to identify qualifying users before aggregating their daily GAAP values for product X. Applying the threshold independently to each purchase would select a different population, even if the query executed successfully. The qualifying-user dataset therefore precedes the daily aggregation, with the relevant inputs and intermediate results retained as data objects. The reported series reaches a March~10 mean of \emph{45.89}. The Host registers the series and its chart with references to their generating operations, so a later change to the population rule can be traced to the affected extract and aggregates. This is the case-level realization of data-native execution, not merely a chart-generation step.

\noindent\emph{Step 4: Use semantic evidence to guide the breakdown.}\enspace The peak motivates further investigation. In the illustrative narrative, the Host consults databridge's business-event relationships and follows a March~7 renewal-batch lead involving northern enterprise customers. This lead connects the investigation to the region and customer-type dimensions. The Host compares those groups and their intersection under the same metric and eligibility definitions. The reported March~10 mean for northern enterprise users is \emph{87.56}. These findings locate a group warranting further inspection, while the dated event supplies a possible business explanation. The northern-region and enterprise-user groups overlap, so their means cannot be added to attribute the peak. Neither the intersection's high mean nor temporal proximity establishes which orders belong to the batch or how much it contributes.

\FloatBarrier

\noindent\emph{Step 5: Check the evidence and deliver a bounded result.}\enspace In the self-judge design, independent checking would examine the population definition, aggregation grain, workflow coverage, and evidence supporting the explanation. An incorrect qualifying-user filter calls for recomputation of dependent results; an unsupported event attribution calls for additional evidence or a narrower conclusion. Findings return to the host. A defensible output $y_t$ reports the observed daily peak and customer breakdowns, identifies the renewal batch as a lead, and makes the missing order-level link explicit, with references to the supporting datasets and charts.

\noindent\emph{Step 6: Incorporate clarification into the current investigation.}\enspace In the illustrative interaction, the analyst first says, ``For our reviews, show region and user type first.'' This is a presentation convention, distinct from the enterprise metric definition. The analyst then asks, ``Which March~10 orders from northern enterprise customers belong to the March~7 renewal batch, and how much of the rise in GAAP value per user do they explain?'' The question refines the required evidence from a customer-level association to a transaction-level account. The host would revise the plan, agree on the comparison period where necessary, retrieve the applicable order-to-batch bindings, and recompute the contribution under the same population and metric definitions. Existing results can be reused only where their inputs remain valid.

This continuation advances the current state $x_{t,s}$; it does not itself change the shared harness. Its output would need to identify the matched orders, show the applicable accounting calculation, and distinguish an arithmetic contribution from a causal claim. If a binding or reference calculation is unavailable, that limitation remains explicit rather than being replaced by a guessed percentage. A later out-of-session review could inspect the original request, amendments, operations, and artifacts and recommend corrective work without rewriting the original record.

\noindent\emph{Step 7: Separate scoped reuse from a shared-method proposal.}\enspace The observability platform retains the task evidence, checking findings, and user feedback for the proposed RSI framework. With confirmation of ownership and scope, the region-and-user-type presentation convention could become an operations workspace asset; it should not become an enterprise-wide rule or override a later one-off request. A reusable operations-specific procedure could likewise become a scoped skill. These proposals follow the user/workspace asset path.

A shared-method revision requires a different argument. In the illustrative diagnosis, the workflow retrieves a relevant event and compares customer groups but does not require a link to the underlying business records. The follow-up reveals a need, not by itself a defect in the original request's fulfillment or evidence of a recurring system limitation. If review of the original method and comparable tasks establishes a reusable coverage gap, RSI can propose requiring an event lead to be tested against corresponding records and, where supported, quantified under the metric definition. The method retains the general procedure; business-specific definitions and bindings remain in databridge. Checked cases can support evaluation through the benchmark path.

\noindent\emph{Step 8: Evaluate, authorize, and reuse within the right scope.}\enspace In the proposed continuation, the Evaluation Platform compares the candidate method with the baseline on relevant tasks, with data and unaffected settings held fixed. Cases should check both supported attribution and situations where evidence is insufficient, while regression cases check that a straightforward trend request is not forced into unnecessary investigation. The candidate must improve the intended coverage without replacing missing evidence with confident explanations. Evaluation evidence then supports the appropriate review decision. A shared revision requires the shared publication process, whereas the Operations convention requires confirmation within its own scope. Accepted changes are versioned and released to their owning components, with a known version available for rollback.

To illustrate subsequent reuse, consider a Finance task $t+1$ about the same March~10 peak, now requiring ledger-level evidence rather than an operations-oriented breakdown. The Host would retrieve the Finance context and applicable transaction-to-ledger bindings and, if the revised skill had been accepted, apply its evidence-linking procedure. It should not inherit the operations presentation convention or assume that the renewal lead must explain the Finance result. The new analysis supplies its own evidence and feedback. If no change was accepted, $\mathcal H_{t+1}=\mathcal H_t$; the task index alone does not imply an upgraded version or an improved outcome.

The walkthrough connects a request to grounded data operations, inspectable findings, clarification, and governed reuse. Maintained metric definitions and bindings support adaptive semantic grounding; the analyst's follow-up and scoped conventions support context-aware intent resolution; evaluated method changes support controlled harness evolution. These are the three capabilities in Section~\ref{sec:system-capabilities}, realized through the distinct within-task and cross-task responsibilities of the architecture.

\FloatBarrier

Figure~\ref{fig:walkthrough-plan-confirmation} shows the user-facing interface of QwenPaw-Data 2.0, illustrated with a sample-dataset task. The \emph{analysis conversation} presents the agent's messages and actions, the \emph{plan-confirmation dialog} makes confirmation needs visible, and the \emph{task panel} shows the execution plan and progress. The functions underlying all three views are accessible through direct conversation with the agent. Users can request analyses, inspect or revise plans, confirm or clarify actions, and query or adjust tasks in the conversation, without opening the corresponding panels or manually operating their controls. The agent translates these instructions into host operations and updates the displayed plans, confirmation state, and task progress accordingly. The interface views therefore complement, rather than replace, direct user--agent interaction.

\section{DataBridge: The Semantic Layer}
\label{sec:databridge}

DataBridge provides the ontology-based semantic foundation for the architecture in Section~\ref{sec:overall-architecture}. It connects a user's question to business concepts, analytical definitions, physical data, and applicable user context. The ontology maintained by databridge defines the types, properties, relationships, and constraints through which these assets can be interpreted together; the Knowledge Graph (KG), Metadata Graph (MG), and User Graph (UG) organize their instances and cross-graph references. This is more than a catalog of terms or a collection of disconnected graphs: a metric can be traced to its population rule, computational definition, and source fields, while a reporting convention remains attached to its intended context. The host retrieves these connections through MCP to support the next analytical operation, rather than loading the entire ontology into every step.

\begin{figure}[htbp]
  \centering
  \includegraphics[width=\linewidth]{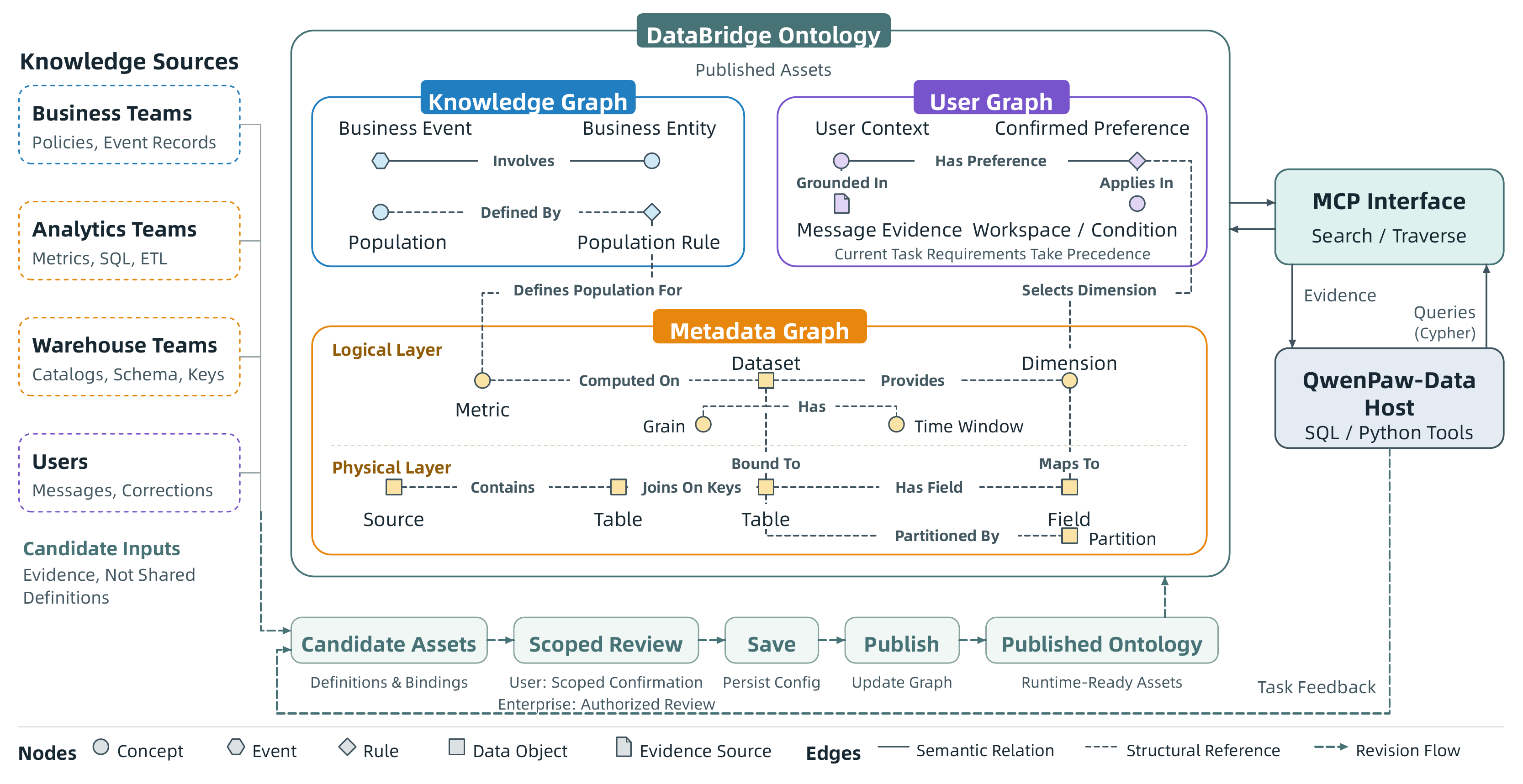}
  \caption{DataBridge's ontology-based semantic architecture. The Knowledge Graph connects business entities, events, and rules; the Metadata Graph separates analytical definitions from physical bindings; and the User Graph links preferences to their evidence and scope. Source materials and task feedback inform candidate assets. Following scoped review, accepted assets are saved and published for Host retrieval through MCP. User context guides interpretation without overriding shared definitions or current task requirements.}
  \label{fig:databridge-architecture}
\end{figure}

Figure~\ref{fig:databridge-architecture} shows how enterprise and user knowledge enters this foundation and becomes available to the Host. Business teams supply policies and event records, analytics teams contribute metric definitions and computational logic, warehouse teams provide catalogs and structural metadata, and users supply messages and corrections. These sources establish different kinds of evidence, not interchangeable authority to define enterprise meaning. Figure~\ref{fig:gaap-ontology} uses the product~X example from Section~\ref{sec:walkthrough} to illustrate ontology construction, runtime exploration, and candidate updates. As in the walkthrough, the daily and segment means are reported findings; the renewal-batch investigation and subsequent updates are illustrative.

\FloatBarrier

\subsection{Ontology Design for Semantic and Intent Resolution}

The intent resolution principle in Section~\ref{sec:problem-formulation} requires the system to distinguish the initial request from requirements clarified during analysis. The ontology gives this distinction a semantic basis. A question must first be interpreted through the business objects and rules it concerns, then expressed through suitable metrics and dimensions, and finally bound to accessible data. User context can refine that interpretation without silently changing the enterprise definition. Typed relationships connect these decisions while preserving their different roles.

The KG represents business entities, events, relationships, and applicable rules, retaining references to documentary evidence. A relation between a renewal batch and a customer group identifies a possible analytical lead; it does not establish the contribution of that event to a revenue change. A population rule states which users qualify, but its implementation requires the metric and data bindings referenced through the MG. Business relationships therefore guide interpretation and investigation without substituting for calculation or evidence checking.

The logical layer of the MG represents datasets, metrics, dimensions, and calculation conventions, including the applicable grain and time window. Its physical layer describes sources, tables, columns, join keys, and partition constraints. Cross-layer bindings connect an analytical definition to the data that implements it. Keeping these layers distinct allows the same business metric to have dataset-specific calculations, while preventing the existence of a column from being mistaken for evidence that it expresses the intended measure.

The UG associates a user's background, durable preferences, and conditional reporting rules with the business assets and contexts to which they apply. An Operations preference to show region and user type first concerns presentation within that workspace, not the shared definition of GAAP value. A different requirement in the current task can take precedence without rewriting the stored convention. Ownership, applicability, and source evidence remain relevant when a personal convention is proposed for wider use.

\begin{figure}[htbp]
  \centering
  \includegraphics[width=\linewidth]{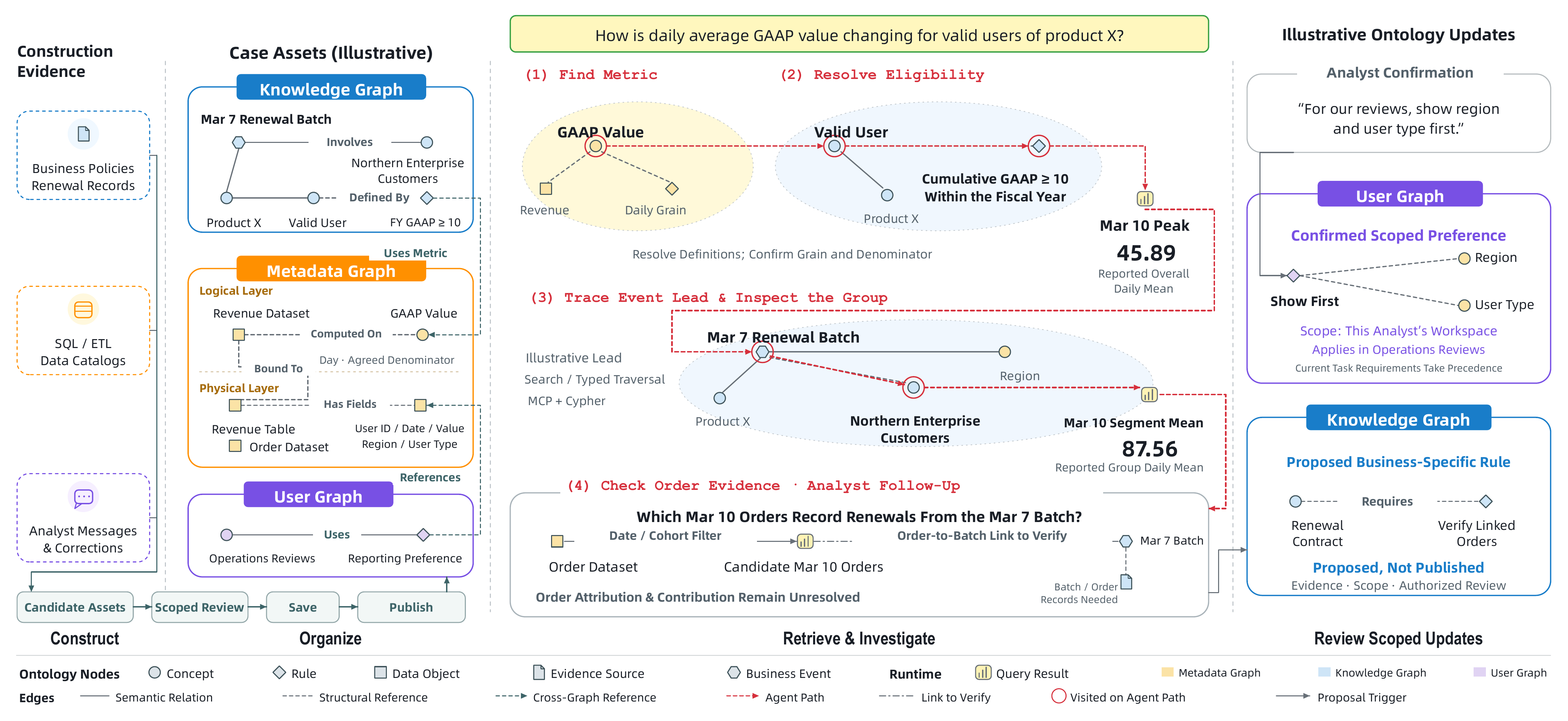}
  \caption{Ontology construction, exploration, and illustrative updates in the product~X GAAP example. Linked semantic assets guide metric and fiscal-year eligibility resolution, daily aggregation, and an illustrative March~7 renewal-batch investigation. The reported March~10 daily means are 45.89 overall and 87.56 for northern enterprise users. Order attribution and the batch's contribution remain unresolved and require order-to-batch evidence. The illustrative updates distinguish a confirmed reporting preference scoped to the analyst's workspace and Operations reviews from a proposed business-specific verification rule requiring evidence, applicable scope, and authorized review before publication.}
  \label{fig:gaap-ontology}
\end{figure}
\FloatBarrier

In Figure~\ref{fig:gaap-ontology}, the valid-user concept is linked to an eligibility rule requiring a fiscal-year cumulative GAAP value of at least~10. The rule references the enterprise's GAAP revenue metric, whose calculation and daily aggregation are connected to the revenue dataset through the MG. Physical bindings identify the user, date, value, and dimension fields. The UG can select reporting dimensions within the Operations context. Together, these links specify what is measured, for whom, from which data, and under which reporting convention. The eligibility period and daily-mean denominator remain explicit parts of that specification.

\subsection{Evidence-Grounded Construction and Publication}

Ontology construction in databridge connects heterogeneous evidence to the shared semantic model rather than treating every extracted statement as an accepted definition. Business documents provide candidates for entities, events, and rules. A lightweight document index keeps supporting material discoverable even before its terminology has been formalized. DataBridge reconciles mentions by business identity and retains aliases and source references, so a later mention can strengthen an entity's evidence without acquiring authority to overwrite its policy or event date. Ambiguous identities require further evidence rather than an unsupported merge.

Physical discovery reads source catalogs to establish structural facts. Logical profiling uses ETL expressions, historical SQL, and documentation to propose datasets, metrics, dimensions, and their bindings. These construction paths are complementary: catalogs can establish that a field exists, while a computational record suggests how it has been used. Historical SQL may encode a task-specific population, filter, reporting window, or join. Its recurrence alone does not make those assumptions an enterprise-wide definition. Bounded samples can help inspect values and bindings, but business applicability still requires the relevant source evidence and review.

User messages supply a separate path for contextual assets. A proposed preference or conditional rule must retain its conversational evidence and be associated with the visible KG or MG assets it references. DataBridge reconciles it with existing context and distinguishes an explicitly confirmed convention from an inferred preference or temporary instruction. The resulting scope governs reuse; confirmation by one user does not by itself authorize publication for every workspace.

Candidate definitions and bindings are staged for inspection and editing before accepted content is saved and published to the queryable graph. Configuration persistence and graph publication are distinct operations: saved content may still require republication if the graph update fails. This boundary matters because an execution-time reader can otherwise encounter earlier bindings despite a successful configuration change. Construction is complete for runtime use only when the relevant published representation is available, not merely when a candidate has been extracted.

\subsection{Task-Driven Ontology Exploration}

DataBridge exposes an authorized asset space through MCP. The Host first inspects the available node and relationship types, then uses text or semantic search to identify entry points by names, aliases, or related concepts. Native Cypher queries follow typed links among definitions, datasets, physical structures, user context, and evidence. Search suggests where to begin; traversal establishes the connections needed for the current question. Retrieval remains within the caller's scope, and bounded responses make truncation visible so that the Host can refine an incomplete query.

This is task-driven exploration rather than a fixed retrieval chain. At analytical step $s$ of task $t$, the assets retrieved from databridge contribute to the selected context $C_{t,s}$. Findings, user clarification, or checking results can change the information needed for the next operation. The Host can return to the ontology to inspect an alternative metric, resolve a population ambiguity, locate a new binding, or follow an event related to an observed change. It combines this context with the current data objects and the method from Skill-Hub. DataBridge supplies semantic evidence and metadata; SQL and Python execution remain responsibilities of the Host's tools.

The example in Figure~\ref{fig:gaap-ontology} starts with the GAAP metric and follows the eligibility rule to the revenue dataset. The Host identifies qualifying users before constructing the daily series. After the March~10 peak, the illustrative path returns to the KG for a March~7 renewal batch and uses its customer-group relationships to guide regional and user-type breakdowns. The analyst's follow-up then requires a different link: which March~10 orders record renewals from that batch? Identifying candidate orders by date and cohort is insufficient without evidence connecting those orders to the batch. The unresolved link is an information requirement to investigate, not an edge that can be asserted from temporal proximity or segment means.

\subsection{Scoped Maintenance and Governed Ontology Evolution}

Maintaining the ontology requires distinguishing structural refresh from changes in business meaning. A schema change can invalidate a physical binding, while a revised eligibility or accounting rule can alter the interpretation of an unchanged field. Updated catalogs refresh structural facts; related logical bindings and dependent analyses may still require reassessment. Revised business definitions require review within the relevant authority and scope. Provenance helps identify the assets affected by new or withdrawn evidence rather than allowing the latest material to replace all earlier knowledge indiscriminately.

Task feedback can motivate contextual corrections and new relationships. In the illustrative update in Figure~\ref{fig:gaap-ontology}, the analyst's confirmation supports a UG preference to show region and user type first in Operations reviews. Its scope remains attached to that reporting context. The order-level follow-up may also motivate a business-specific KG rule requiring associated orders to be checked when reviewing a renewal contract. The figure presents this as a proposal: its source, applicability, and authority must be established before adoption. A general analytical procedure for linking event leads to records is a different asset, maintained in skill-hub as described in Section~\ref{sec:walkthrough}; it should not be encoded as an enterprise fact solely because one task needed additional analysis.

Some limitations concern the semantic model or retrieval facilities rather than an individual asset. The proposed RSI framework can use task evidence to motivate reviewed changes to ontology content, schema, or query interfaces, with comparative evaluation appropriate to the affected scope. Adoption remains separate from diagnosis, and subsequent tasks provide evidence for reassessing the change. Section~\ref{sec:rsi} develops this governed process. Ontology evolution is therefore a governed change to maintained knowledge, not an automatic rewrite after each request.

This organization connects the ontology to the three principles developed earlier (see Section~\ref{sec:principles}). Explicit definitions, bindings, and source references support data-native traceability; enterprise, user, and task context support continuing intent resolution; and scoped, assessed revisions connect experience to human--harness co-evolution. Together, construction, exploration, and maintenance support adaptive semantic grounding as business meaning and data structures change, while leaving execution and upgrade authorization with the components responsible for them.

\section{Execution Support Framework}
\label{sec:host}

DataBridge connects analytical questions to business meaning, computational definitions, and physical data. Execution support carries this grounding into an investigation: it supplies reusable procedures, coordinates data operations and their state, and checks whether the resulting evidence addresses the user's requirements. The Execution support framework brings these responsibilities together through skill-hub, host, and self-judge. As shown in Figure~\ref{fig:execution-support-framework}, skill-hub provides methods and checking criteria; host turns them into executable work and retains its records and artifacts; and self-judge assesses that work and returns findings for correction. Users can clarify requirements and steer the investigation as evidence emerges.

This organization develops the data-native and intent resolution principles in Section~\ref{sec:principles}: execution must remain traceable to data and computations, but also responsive to what the user needs to learn. Its records and feedback provide a basis for subsequent human--harness co-evolution, without making every task correction a shared system change. The following subsections proceed from methodological support to runtime coordination and independent assessment. This is an explanatory order, not a one-pass pipeline; findings, clarification, and checks can prompt renewed method selection, semantic retrieval, or planning.

\subsection{Skill-Hub: Methodological Support for Execution}
\label{sec:skill-hub}

Skill-Hub organizes professional analytical methods as reusable skills, addressing the risk that an agent reconstructing an approach for every request will omit important steps or treat similar tasks inconsistently. Each skill specifies when it applies, its required inputs, an analytical procedure, expected outputs, and criteria for checking them. References provide detailed guidance, while scripts implement reusable computations. The agent loads the relevant material as needed rather than placing the entire method library in every execution context.

\begin{figure}[!t]
  \centering
  \includegraphics[width=\linewidth]{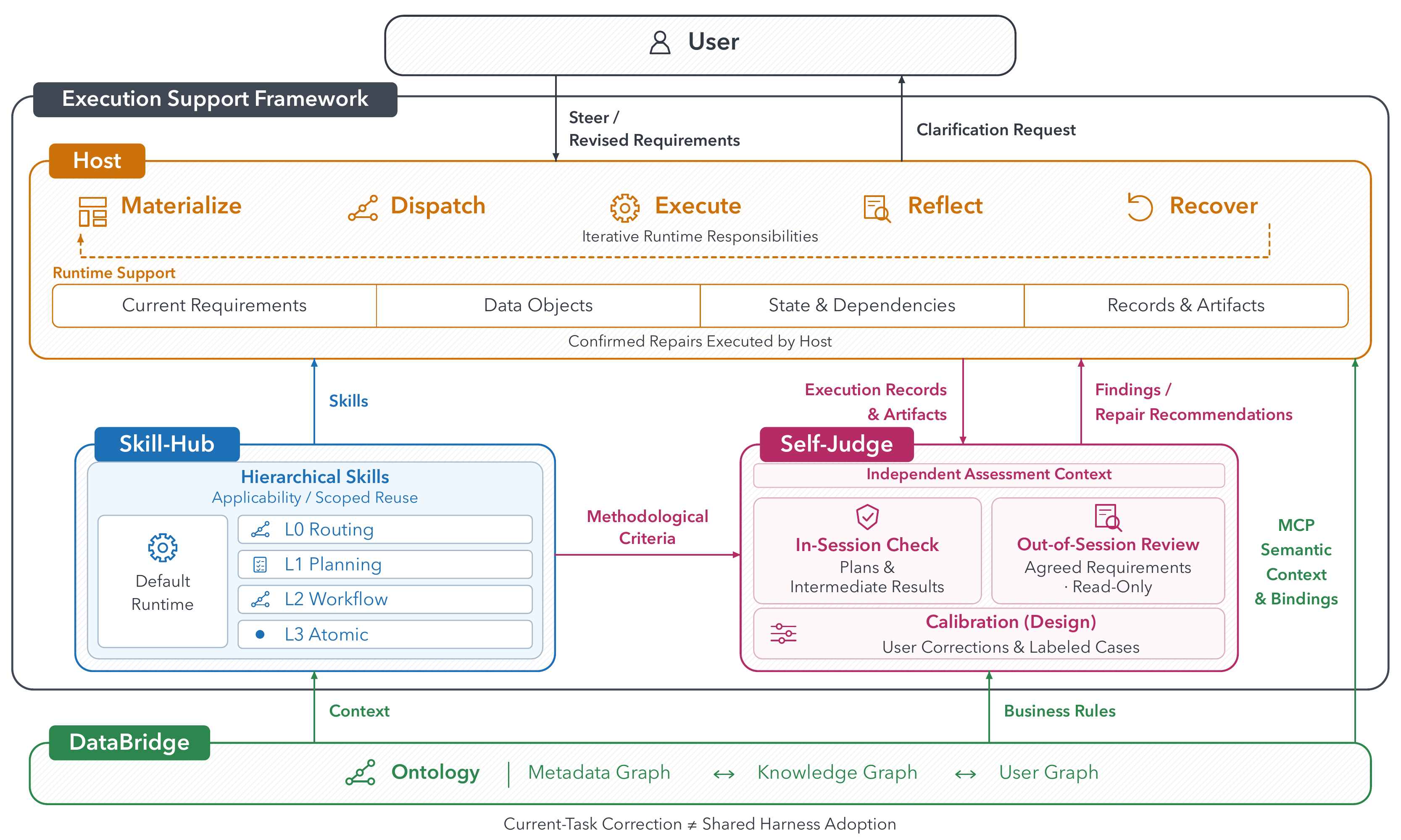}
  \caption{The Execution Support Framework. Host coordinates iterative analysis through explicit requirements, data objects, state, dependencies, and traceable records and artifacts. Skill-Hub supplies reusable methods and methodological criteria; DataBridge supplies semantic context and business rules. The Self-Judge design distinguishes in-session checking from read-only out-of-session requirement review and includes calibration using user corrections and labeled cases. Findings and repair recommendations return to Host, which carries out confirmed repairs. User clarification can revise the investigation, while current-task correction remains distinct from evaluation and authorization of a shared harness change.}
  \label{fig:execution-support-framework}
\end{figure}

The hierarchy in Figure~\ref{fig:execution-support-framework} connects task understanding to concrete operations. Routing identifies the task family; planning specifies the analytical approach, dependencies, and expected deliverables; workflows organize steps and conditions for pursuing a branch; and atomic skills supply reusable computations, transformations, and checks. Default runtime guidance applies across these levels. This organization supports composition rather than requiring every task to traverse a complete workflow. A direct metric lookup need not trigger anomaly diagnosis, and a workflow can reuse an atomic computation without inheriting another workflow's assumptions.

\FloatBarrier

The selected method is combined with definitions, data bindings, and applicable user context from databridge. Keeping procedures separate from enterprise facts supports reuse across data environments~\citep{zeng2026qwenpawdata}, while applicability still depends on the current requirements and the method's assumptions. Lookup considers user-specific skills before central shared skills; a reused preference or procedure must not override the current request. A team-specific workflow can capture recurring review needs within its scope, whereas a shared skill retains the general analytical pattern rather than a team's table names or metric implementation.

Methods also support assessment. Skill specifications, references, and current task context provide a basis for checking required steps, branch conditions, and expected artifacts. In the product~X walkthrough in Section~\ref{sec:walkthrough}, a method can organize population construction, daily aggregation, and a customer breakdown while leaving the eligibility rule and physical bindings in databridge. Its criteria should distinguish an event-related lead from an evidenced contribution. The same methodological support therefore guides both the work undertaken by host and the evidence examined by self-judge, without treating a successful computation as sufficient justification for a conclusion.

\subsection{Host: Coordinating Continuous Analytical Execution}

Host coordinates the current investigation using the user's request, semantic context from databridge, methods from skill-hub, and the available execution tools. It materializes an analytical plan into concrete actions with explicit input dependencies and expected outputs. The runtime responsibilities shown in Figure~\ref{fig:execution-support-framework} connect this plan to execution: dispatch selects the appropriate tools for ready work, execution produces data and artifacts, reflection reassesses the investigation against new evidence, and recovery addresses interruptions or failures. These responsibilities can recur as the analysis develops; they do not require every operation to pass through five separate stages.

The plan and accumulated evidence give continuing execution an explicit state. Using the formulation in Section~\ref{sec:problem-formulation}, $x_{t,s}$ retains the current requirements, available data objects, selected context, and task record at analytical step $s$. SQL tools retrieve data through authorized connections, while sandboxed computations transform intermediate results and generate analytical artifacts. Datasets, queries, charts, and reports retain references to their generating operations and dependencies. Subsequent steps can consume these results rather than depend solely on a conversational summary.

This is the operational role of the data-native principle: host maintains the connection between intended work, performed operations, and the evidence supporting delivery. In the walkthrough, revising the qualifying-user definition requires reassessing the population extract and dependent aggregates; changing the presentation can reuse an aggregate whose inputs remain valid. When a step fails or execution is interrupted, retained state and artifacts help locate the affected work and determine whether to retry, revise, or continue from valid results. Recovery must establish what has already completed before repeating an operation, particularly when it can have external side effects. Traceability supports selective correction and inspection, not a guarantee that every interrupted task can resume unchanged.

User interaction is another input to execution, not merely feedback on a final answer. When ambiguity in the population, reporting period, or business meaning could materially change the analysis, host requests clarification and revises its interpretation and plan. Users can also change scope, priorities, or direction after reviewing findings. As illustrated by Figure~\ref{fig:walkthrough-plan-confirmation}, requests, plan inspection and revision, confirmation, and task management can be expressed directly in the conversation; the interface panels provide complementary views of the same work. Recording these amendments alongside execution evidence keeps the initial request $I_t$ distinct from the requirements ultimately assessed. This supports context-aware intent resolution without promoting a temporary instruction into a durable convention.

\subsection{Self-Judge: Independent Assessment and Calibration}

Self-Judge supports execution by assessing whether plans and results meet the applicable semantic, methodological, and user requirements. A query can execute successfully while using the wrong population, and a correctly computed result can still support a weaker conclusion than the report claims. The assessment design therefore distinguishes in-session checking, which guides an ongoing investigation, from out-of-session review, which examines a completed task. Both use business constraints from databridge, methodological criteria from skill-hub, and the operations and artifacts retained by host. Independence concerns a separate reasoning context and examination of recorded evidence, not authority to change the shared harness.

In-session checks examine a plan, a consequential intermediate result, or a proposed delivery. They assess whether required information is available, important analytical work was omitted, and claims follow from the evidence. A missing definition can prompt retrieval or clarification; an incorrect aggregation grain can require recomputation; and an unsupported attribution can require additional evidence or a narrower conclusion. Findings return to host, which decides and carries out the corrective work. This division keeps execution coordination with host while giving the investigation an assessment perspective separate from the reasoning that produced its results.

Out-of-session review reconstructs the agreed requirements from the initial request and subsequent interaction. With read-only access to the original task record and artifacts, it connects each requirement to the relevant operations and outputs and reports whether it was met, partly met, unmet, or unverifiable. Missing evidence is distinguished from evidence of an incorrect result. For example, the customer-group means in the walkthrough do not establish an order-level renewal-batch contribution; review must examine the claimed contribution and the supporting records, not infer fulfillment from the existence of a chart. Repair recommendations identify the affected requirements and the evidence needed for correction. Confirmed repairs are carried out by host while preserving the original record for inspection.

The assessor itself also requires evaluation. Calibration is designed to use historical reviews corrected by users and labeled benchmark cases to compare findings with independently established outcomes. These comparisons can reveal missed requirements, incorrect warnings, and unsuitable intervention thresholds, informing revisions to checking and review. Where confidence scores are reported, their agreement with labeled outcomes should also be assessed rather than assumed from the judge's own confidence. Calibration is not a substitute for an appropriate computational verifier or business judgment. Review evidence and user corrections can motivate subsequent improvements, but neither kind of assessment alone validates or authorizes a shared update.

Together, methodological guidance, inspectable execution, and independent assessment provide complementary support for analytical work. QwenPaw-Data 1.0 already included hierarchical skills, controlled execution, reflection checks, traceable artifacts, recovery support, and reviewed skill evolution; the 2.0 design builds on that foundation by making continuing user alignment, scoped reuse, and independent requirement assessment more explicit. These mechanisms connect the current investigation to the three capabilities in Section~\ref{sec:system-capabilities}: execution uses maintained semantic grounding, interaction resolves intent, and records expose unmet needs relevant to controlled harness evolution. Section~\ref{sec:rsi} develops the proposed path from this evidence to evaluated and appropriately reviewed changes. Correcting the current analysis and adopting a lasting harness revision remain distinct responsibilities.

\section{Improvement Loop Across Tasks}
\label{sec:rsi}

Correcting an analysis addresses the current task; sustaining analytical quality also requires improving the support available to later investigations. As enterprise definitions change, user requirements develop, and methodological limitations emerge, the execution records, independent assessments, and interaction described in Section~\ref{sec:host} provide evidence about what should be maintained or revised. This section develops the proposed improvement loop across tasks. Recursive self-improvement (RSI) forms its improvement core, organizing diagnosis, candidate formation, and refinement; shared infrastructure connects this work to reproducible evaluation, scoped adoption, and subsequent use. Together, they support controlled harness evolution rather than simply accumulate corrections.

\begin{figure}[!t]
  \centering
  \includegraphics[width=\linewidth]{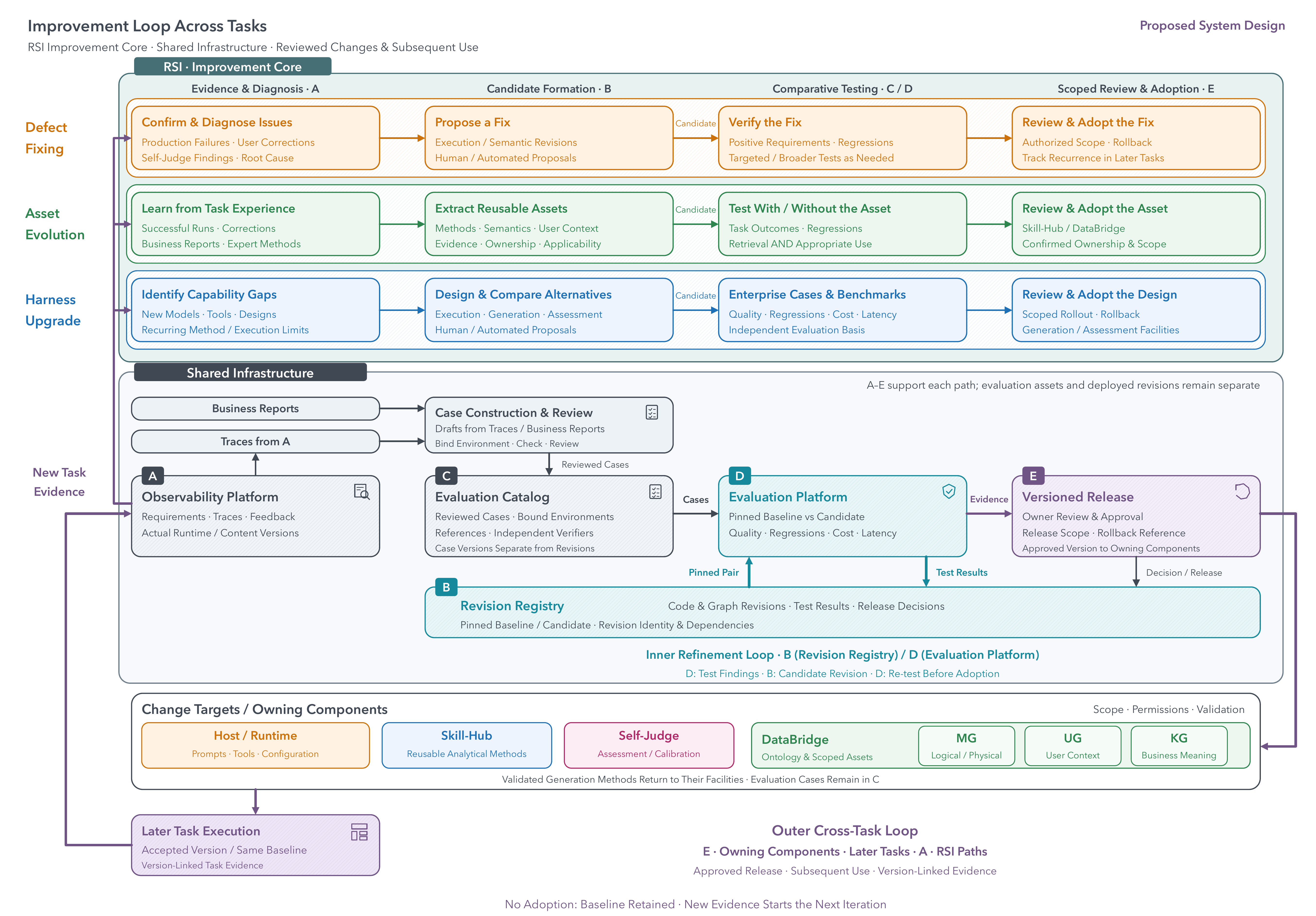}
  \caption{Proposed improvement loop across tasks in QwenPaw-Data 2.0. The RSI core organizes three complementary paths—defect fixing, asset evolution, and harness upgrade—supported by shared infrastructure for observability, revision management, evaluation, and release (A–E). Teal arrows highlight the inner refinement loop between the revision registry (B) and evaluation platform (D), connecting candidate revision to re-testing before adoption. Purple arrows trace the outer loop through scoped release, owning components, and later-task execution, whose version-linked evidence returns to observability (A). Evaluation assets and candidate revisions remain separately versioned; adoption requires review and authorization within the applicable scope.}
  \label{fig:rsi-evidence-flow}
\end{figure}

Figure~\ref{fig:rsi-evidence-flow} shows how these responsibilities operate as one framework. RSI organizes three complementary paths---defect fixing, asset evolution, and harness upgrade---according to the need motivating a change. Five shared services preserve evidence, manage revisions and evaluation assets, compare alternatives, and support authorized release. Task execution and user interaction supply the observations; the owning components make accepted changes available to later work. An inner refinement loop couples candidate revision to testing, while an outer cross-task loop connects adoption and later use to fresh evidence. Neither loop is sustained by candidate-generation algorithms or infrastructure alone.

\subsection{Across-Task Improvement Loop}
\label{sec:rsi-loop}

Section~\ref{sec:problem-formulation} distinguishes the evolving task state $x_{t,s}$ from the harness $\mathcal H_t$ supporting it. Clarification, recomputation, and repair advance the current investigation; they do not themselves authorize a lasting update. The cross-task loop draws on the resulting records and feedback, which RSI examines to determine whether they motivate a candidate $\delta_t$ for subsequent work. A new requirement can extend an analysis without exposing a defect, and a missing source can explain an unsuccessful result without establishing that the harness should change.

Observability and task reconstruction provide the evidence for diagnosis, which locates the need in semantic knowledge, user context, methodology, or execution. RSI uses this evidence to formulate a candidate with an intended effect, rationale, ownership, and applicability; revision management keeps the proposal and its baseline identifiable. Data-native records and dependencies make the diagnosis inspectable, while continuing intent resolution determines which requirements the change should serve. Neither a successful tool call nor user acceptance alone establishes that those requirements were met.

\FloatBarrier

The \emph{inner refinement loop} couples RSI candidate formation to comparative evaluation. The evaluation facilities compare a pinned candidate with its baseline on reviewed cases that have an independent basis for checking the required behavior. Findings can prompt a revised hypothesis, additional evidence, or another candidate, followed by re-testing. Each comparison remains linked to the revisions and conditions it evaluated. Passing the development case is not sufficient evidence of cross-task benefit, and avoiding an error by omitting requested work is not a repair. This loop refines a candidate before release rather than repeatedly modifying the deployed system.

The \emph{outer cross-task loop} begins with the adoption decision. Accepted revisions are released to their owning components within the approved scope; later tasks record the version actually used and supply new outcomes, assessments, and feedback. These observations can confirm continued applicability or reveal another need for revision. If no candidate is accepted, $\mathcal H_{t+1}=\mathcal H_t$: the task index is not a revision counter. Together, the loops are designed to support human--harness co-evolution through user learning, assessed changes, and subsequent experience, without requiring an autonomous upgrade after every task.

\subsection{RSI: Three Complementary Improvement Paths}
\label{sec:rsi-paths}

Within the broader improvement loop, RSI organizes the reasoning and methods used to propose and refine changes. Its three paths differ in their starting evidence, change targets, and validation needs: defect fixing addresses supported behavior that failed; asset evolution asks what experience should become reusable; harness upgrade tests whether a different mechanism can address a capability gap. They can be combined rather than followed as sequential stages, and all rely on the shared evidence, evaluation, and adoption facilities.

\subsubsection{Defect Fixing}

Production failures, findings from self-judge, and user corrections can expose deviations from agreed requirements. A confirmed issue records the triggering conditions, expected behavior and its basis, observed behavior, and supporting evidence. Establishing the failure is distinct from explaining its cause. Investigation follows the execution trace and the harness and databridge content versions used in the run, examining whether the deviation arose from an execution decision, retrieval, a missing definition, or an implementation defect. Similar symptoms can be grouped for investigation without assuming a shared root cause.

The diagnosis guides human or automated proposals to revise prompts, skills, tools, configuration, or semantic content. Validation first checks whether the baseline reproduces the defect under the stated conditions and whether the candidate fulfills the positive requirement. Regression cases test valid behavior that must be preserved. For example, a repair for unsupported choices between ambiguous metrics should not force clarification when the definition is already explicit. A narrow repair may justify targeted tests, while a shared decision-rule change requires broader coverage. Test findings feed further refinement; approval and later version-linked evidence determine where the repair is used and whether the problem recurs.

\subsubsection{Asset Evolution}

Successful analyses, corrections, business reports, and expert methods can supply candidates for reusable assets. Analytical procedures belong in skill-hub; business definitions, physical bindings, and scoped user conventions belong in databridge. A method records inputs, steps, assumptions, checking criteria, and outputs, while a semantic or contextual asset retains its evidence and applicability. This separation extends the reuse boundary in Section~\ref{sec:host}: a shared procedure should not absorb business-specific table names or metric implementations merely because they appeared in a successful task.

Extraction must also distinguish durable experience from a temporary instruction. In the illustrative walkthrough in Section~\ref{sec:walkthrough}, showing region and user type first is an Operations reporting convention, not an enterprise-wide metric rule. A general procedure for linking an event lead to underlying records is a different asset from a business-specific contract-verification rule. Each needs an appropriate owner, scope, and basis for reuse.

Controlled comparisons assess whether a candidate is retrieved and used appropriately on subsequent tasks, not retrieval alone. Tests can compare analysis with and without the asset, or compare asset versions, while holding other conditions fixed. Cross-task cases can preserve confirmed workspace context, change the reporting period, and omit the earlier correction from the new request. Independent checks assess the result as well as user effort: fewer questions accompanied by an incorrect report do not demonstrate learning. Cases with different requirements or outside the asset's scope check that reuse does not override the current request. This path connects accumulated experience to adaptive semantic grounding and context-aware intent resolution.

\subsubsection{Harness Upgrade}

Some needs call for a different mechanism rather than a specific repair or an individual asset. Recurring limitations, stronger models, new tools, and architectural alternatives can motivate changes to operation selection, evidence retention, or execution coordination. Unlike defect fixing, this path need not begin with a reproducible failure. The proposal states the capability it is intended to improve; a newer model or a more flexible tool creates an opportunity for evaluation, not evidence of benefit by itself.

Evaluation compares the alternative with a pinned baseline on enterprise cases and applicable public benchmarks, considering quality, regressions, cost, and latency under consistent conditions. Business-grounded cases exercise definitions, data relationships, and interaction that public benchmarks may not capture. Model, tool, and configuration changes are isolated where possible; when several components change together, the comparison supports a claim about that configuration rather than an unsupported attribution to one component.

This path also covers mechanisms that generate and assess analytical support. Revised cold-start profiling or experience-extraction methods are evaluated through the assets they produce and their effects on independent downstream tasks. Revisions to self-judge require comparison with independently established requirements and outcomes, not their own judgments alone. Validated methods return to their generation or assessment facilities, whereas reviewed benchmark cases remain available to evaluation. RSI is therefore recursive in its targets as well as iterative in its workflow: the mechanisms that form assets and assess experience can themselves be improved under the same evaluation and adoption boundaries.

\subsection{Shared Infrastructure for Iteration and Adoption}
\label{sec:rsi-infrastructure}

The shared infrastructure is part of the improvement capability, not merely a record of RSI outputs. The five services in Figure~\ref{fig:rsi-evidence-flow} make task evidence reusable, comparisons reproducible, and accepted revisions traceable into later work. They also support review and maintenance within the applicable ownership boundaries. Their labels A--E identify responsibilities rather than stages in a single linear pipeline: the evaluation catalog, for example, supplies an independent input to testing rather than an intermediate candidate version.

The \emph{observability platform (A)} retains requirements, traces, checking findings, artifacts, and user feedback, linked to the runtime version actually used. It supports reconstruction and diagnosis while preserving the original record. The \emph{revision registry (B)} manages baseline and candidate versions of code, configuration, skills, and databridge content, linking them to their rationale, scope, test results, and adoption decisions. A change spanning execution and semantic content identifies the combination under comparison, so its effects can be traced across experiments and later use.

The \emph{evaluation catalog (C)} provides reviewed cases that bind requirements to data and semantic environments, reference outcomes, and verifiers. Traces and business reports can inform drafts, but environment binding and independent checks precede catalog entry; a source report's answer is not an unquestioned reference. Repair cases establish failure conditions and positive requirements, while broader benchmark sets assess analytical capabilities. They can share construction facilities without becoming interchangeable. Candidate revisions and evaluation assets remain separately versioned, with reference answers and verifiers kept on the evaluation side. Development and independent evaluation should also be separated by source to avoid leakage through overlapping sessions or reports.

The \emph{evaluation platform (D)} combines pinned revisions with reviewed cases and runs comparisons from the designated starting state. Conditions other than the factor under test are held fixed, and outcomes, regressions, cost, and latency are recorded against each evaluated revision. For an asset change, the source data and independent correctness basis remain fixed even though the semantic or methodological asset varies. Missing prerequisites or environmental drift can invalidate a comparison and must be reported rather than counted as gains. Findings return to candidate refinement. When the evaluation procedure itself changes, its effect requires separate assessment: a higher score under a different verifier does not by itself establish a better harness.

The \emph{versioned release service (E)} deploys accepted revisions following review within the relevant ownership boundary. User or workspace owners confirm scoped conventions and methods, while enterprise authority governs shared definitions and capabilities. Semantic and context revisions return to databridge, analytical methods to skill-hub, and execution changes to host and its supporting facilities, as in Section~\ref{sec:overall-architecture}. Dependency records and a known rollback version make adoption traceable and revisable. Subsequent evidence returns to A with the version actually used, closing the outer loop. Evaluation informs authorization but does not replace it.

\subsection{Improvement as a Systems Engineering Process}
\label{sec:benchdesign}

The cross-task improvement capability emerges from the coordination of RSI, shared infrastructure, user review, and the components that maintain and execute adopted changes. RSI supplies methods for diagnosing needs and refining candidates; infrastructure preserves the evidence and conditions needed to test and use them. Review establishes the permitted scope, and subsequent execution reveals whether the resulting support remains useful. Reviewed cases and version-linked records can also extend the basis for future evaluation and diagnosis even when no harness revision is adopted.

This organization connects the challenges in Section~\ref{sec:overall-architecture} to the three system capabilities. Reviewed revisions to definitions and bindings support adaptive semantic grounding as business meaning and schemas change. Scoped context and method reuse support context-aware intent resolution as user needs develop. Evaluated changes to methods and execution mechanisms support controlled harness evolution when recurring limitations require more than a task-specific correction. Data-native traceability, continuing intent resolution, and human--harness co-evolution jointly connect these responsibilities; improvement is not a separate activity detached from analytical use.

The framework remains a staged design built on existing tracing, replay, asset-maintenance, and evaluation facilities. Automated case construction, coordinated validation of execution and graph revisions, and integration with release control remain development targets, not evidence of completed autonomous improvement. A cycle may end in adoption, further investigation, or retention of the baseline. The objective is sustained analytical quality through a process that can explain, evaluate, and reassess changes as enterprise requirements and available capabilities evolve.

\section{Evaluation}
\label{sec:evaluation}

We evaluate QwenPaw-Data 2.0 on five public benchmarks that test complementary demands of enterprise analytics: UCB DataAgentBench (DAB) for question answering over heterogeneous data~\cite{dab}, BIRD-INTERACT for interactive database tasks~\cite{birdinteract}, MIT KramaBench for data-lake-to-insight pipelines~\cite{kramabench}, DataSpace for verifiable analytics over heterogeneous workspaces~\cite{dataspace}, and DAComp-DA for open-ended analytical reports~\cite{dacomp}. This breadth matters for the system design in Section~\ref{sec:overall-architecture}: an enterprise data agent must coordinate context, methods, and execution across different task conditions, rather than excel only at generating queries over a prepared table.

\begin{table}[t]
  \centering
  \caption[Summary of the five public benchmarks]{Current public-benchmark results. CS and FS denote clarification and follow-up success; NR denotes normalized reward. Scores retain benchmark units, and pp denotes percentage points. Rankings refer to the reported comparison sets.}
  \label{tab:evaluation-summary}
  \small
  \setlength{\tabcolsep}{3pt}
  \renewcommand{\arraystretch}{1.12}
  \begin{tabular}{@{}P{0.15\linewidth}P{0.28\linewidth}P{0.29\linewidth}P{0.20\linewidth}@{}}
    \toprule
    \rowcolor{tablehead}
    \textbf{Benchmark} & \textbf{Scope / base model} & \textbf{Score} & \textbf{Highlight} \\
    \midrule
    DAB & 54 questions; Opus 5.5 / Qwen3.8-Max / Qwen4-Max & Weighted pass@1: 90.33\% / 82.01\% / 85.62\% & Closed / open leads; $+1.34$ / $+2.69$ pp \\
    BIRD Full & 600; Qwen4-Max & CS 48.83\%; FS 26.33\%;\newline NR 42.08 & Rank 2 overall; first China \\
    BIRD Lite & 300; Qwen3.8-Max & CS 41.33\%; FS 26.67\%;\newline NR 36.93 & Rank 1, all metrics \\
    KramaBench & 104; Qwen3.7-Max & Base 68.32; reuse 76.82 points & $+8.50$ points; above human expert (76.75) \\
    DAComp-DA & English DA, 100; Qwen3.7-Max & Base 62.38\%; reuse 63.16\% & $+0.78$ pp; base lead 11.54 pp \\
    DataSpace & Qwen4-Max & Task accuracy: Base 92.44\%; reuse 93.90\% & $+1.46$ pp with reuse; Rank 1 by 0.49 pp \\
    \bottomrule
  \end{tabular}
\end{table}

\emph{Key take-away results.}
As shown in Table~\ref{tab:evaluation-summary}, the results establish strong performance across all five benchmarks. QwenPaw-Data achieves \textbf{90.33\%} general-track pass@1 on DAB and leads both the reported closed-weight and open-weight comparisons. It ranks \textbf{first overall on BIRD-INTERACT Lite} and \textbf{second overall on Full}, where it also leads systems using models developed in China. With experience reuse, it reaches \textbf{76.82} on KramaBench, exceeding the strongest competing system in the reported comparison and human experts, and \textbf{63.16\%} on DAComp-DA, extending a base-system advantage of \textbf{11.54 percentage points} over the strongest reported baseline. On DataSpace, experience reuse raises task accuracy from \textbf{92.44\%} to \textbf{93.90\%}, a gain of \textbf{1.46 percentage points}. QwenPaw-Data ranks \textbf{first}, \textbf{0.49 percentage points} ahead of AskRUI~\cite{dataspaceleaderboard}. These results show that the system's strengths extend from data access and computation to interaction, multi-stage processing, and analytical delivery.

The evaluation also distinguishes end-to-end task performance from the effects of experience reuse. KramaBench and DAComp-DA compare configurations with and without reuse while retaining the Qwen3.7-Max base model. On DataSpace, both configurations use Qwen4-Max. These comparisons examine the contribution of accumulated analytical guidance; they do not substitute for validation of every path and release mechanism in the broader improvement framework of Section~\ref{sec:rsi}. Rankings refer to the cited comparison sets, and scores follow each benchmark's own protocol.

\subsection{DataAgentBench: Accurate Answers over Heterogeneous Data}
\label{sec:eval-dab}

The 54 questions in DAB require agents to locate relevant data and apply the requested calculation correctly~\citep{dab}. Correctness depends on source selection, filters, and aggregation grain, not merely whether a query executes. The benchmark reports pass@1 by averaging per-question pass rates within each dataset and then weighting datasets equally. It therefore tests the coordination of data discovery and computation across heterogeneous datasets.

\begin{figure}[!t]
  \centering
  \includegraphics[width=\linewidth]{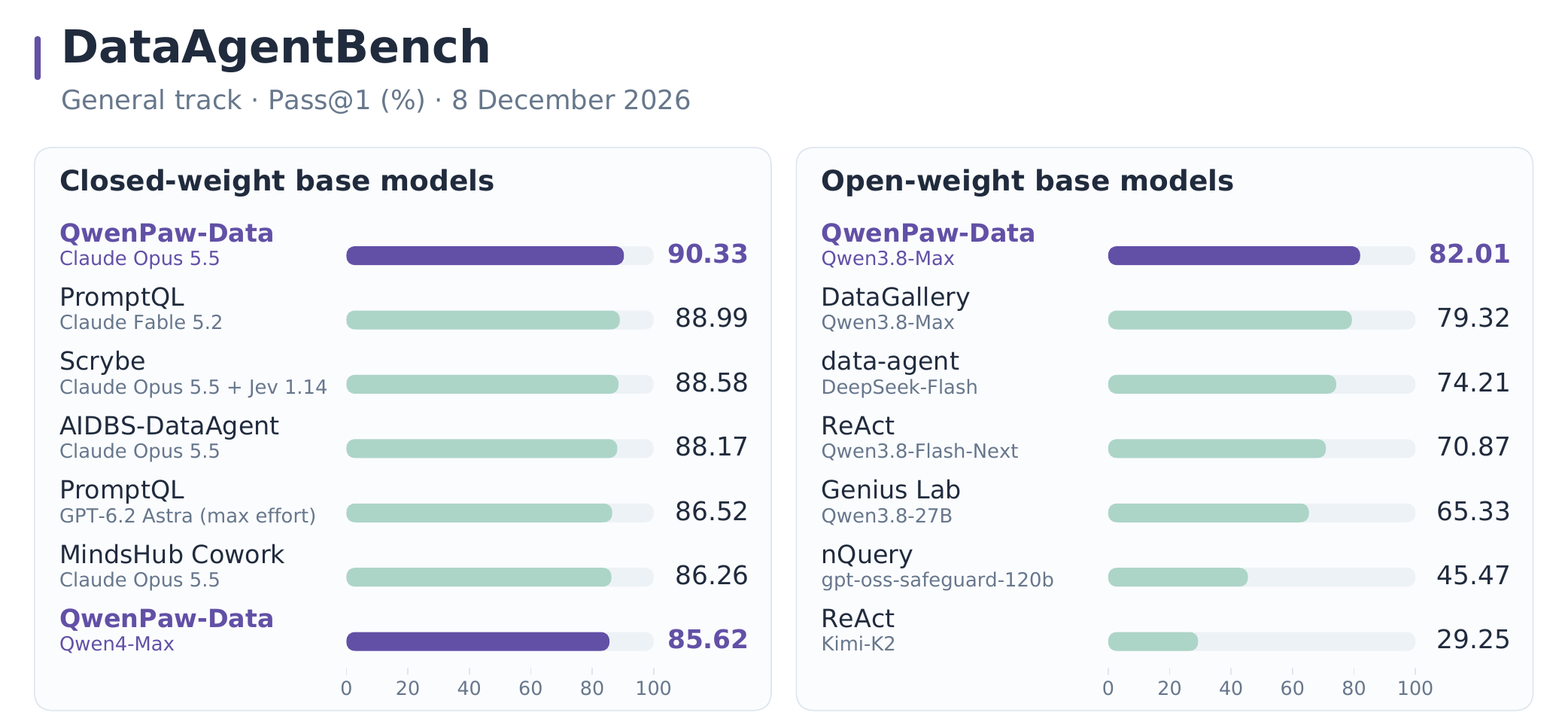}
  \caption{DAB general-track pass@1 for leading submissions in the reported closed-weight and open-weight comparisons. QwenPaw-Data reaches 90.33\% with Claude Opus 5.5 and 82.01\% with Qwen3.8-Max; its Qwen4-Max configuration scores 85.62\%. Rankings and margins refer to the displayed configurations, which need not share the same base model.}
  \label{fig:eval-dab}
\end{figure}

Figure~\ref{fig:eval-dab} presents the leading general-track submissions for closed-weight and open-weight models~\citep{dableaderboard}. With Claude Opus 5.5, QwenPaw-Data achieves \textbf{90.33\%}, ranking \textbf{first in the reported closed-weight comparison} and exceeding PromptQL with Claude Fable 5.2 by \textbf{1.34 percentage points}. With Qwen3.8-Max, it achieves \textbf{82.01\%}, leading the reported open-weight comparison and outperforming DataGallery with the \emph{same base model} by \textbf{2.69 percentage points}. The Qwen4-Max configuration reaches \textbf{85.62\%}, the highest score among systems using models developed in China in the reported comparison. Leading results with both closed-weight and open-weight configurations indicate that the system's competitiveness is not confined to one base model. The PromptQL comparison concerns complete configurations with different base models; the DataGallery comparison holds the base model fixed.

These results support the data-native execution approach developed in Sections~\ref{sec:problem-formulation} and~\ref{sec:host}. QwenPaw-Data treats a data question as a sequence of operations: available schema and data context guide source selection and computation, while intermediate results and their dependencies support inspection and correction. Analytical procedures and checks address missing conditions that execution success alone would not reveal. DAB thus provides evidence of accurate end-to-end data question answering, consistent with the coordination of grounding, methods, and execution.

\begin{figure}[!htbp]
  \centering
  \includegraphics[width=\linewidth]{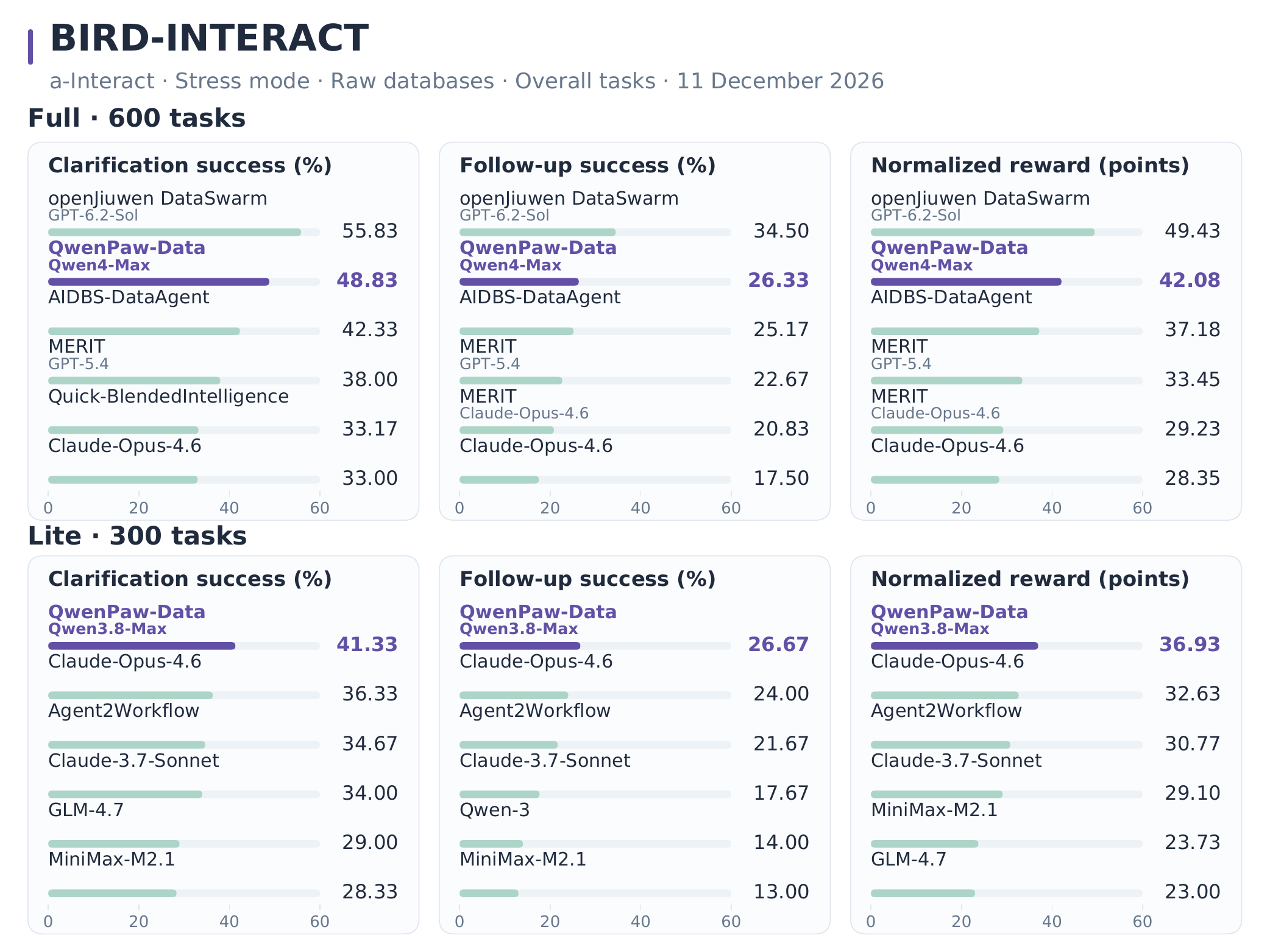}
  \caption{BIRD-INTERACT results under a-Interact, Stress mode, and raw-database settings. QwenPaw-Data leads the reported Lite comparison on clarification success, follow-up success, and normalized reward. On Full, it ranks second overall and first across these metrics among systems using models developed in China.}
  \label{fig:eval-bird}
\end{figure}

\subsection{BIRD-INTERACT: Resolving Requirements through Interaction}
\label{sec:eval-bird}

BIRD-INTERACT tests database tasks in which the initial request can be ambiguous and follow-up requirements can change the required delivery~\citep{birdinteract}. Database documentation, a hierarchical knowledge base, and a simulated user supply context; executable tests check completion. Our evaluation uses \textit{a-Interact} in Stress mode over raw databases, covering query and management tasks with 600 tasks in Full and 300 in Lite. Clarification success measures fulfillment of the initial requirements, while follow-up success requires satisfying both initial and subsequent requirements. Normalized reward is the combined performance measure~\citep{birdleaderboard}.

QwenPaw-Data delivers leading results on both task sets (Figure~\ref{fig:eval-bird}). On Full, the Qwen4-Max configuration achieves \textbf{48.83\%} clarification success, \textbf{26.33\%} follow-up success, and \textbf{42.08} normalized reward. It ranks \textbf{first on all three metrics among systems using models developed in China} and \textbf{second overall}, behind openJiuwen DataSwarm, in the reported comparison. On Lite, the Qwen3.8-Max configuration achieves \textbf{41.33\%}, \textbf{26.67\%}, and \textbf{36.93}, respectively, taking \textbf{first place overall on all three metrics}. Leading both requirement fulfillment and the combined reward shows that the result is not limited to a single interaction measure.

BIRD-INTERACT provides the most direct test here of \emph{context-aware intent resolution}. As described in Section~\ref{sec:host}, clarification updates the current interpretation and plan, and confirmed constraints remain part of the execution state when a follow-up redirects the task. Available context, execution findings, and checks can prompt further retrieval or clarification. The results are consistent with this integration of dialogue and execution under a limited interaction budget. Follow-up success remains substantially lower than clarification success on both sets, identifying preservation and fulfillment of evolving requirements as a continuing challenge despite the strong relative rankings.

\subsection{KramaBench: Orchestrating Data-Lake-to-Insight Pipelines}
\label{sec:eval-krama}

KramaBench comprises 104 challenges spanning 1,700 files from 24 sources across six domains~\citep{kramabench}. Tasks require source discovery, extraction, cleaning, integration, analysis, and modeling rather than beginning with a single analysis-ready table. An incorrect file selection or preprocessing step can invalidate downstream conclusions even when later computations execute successfully. The benchmark therefore tests the coherence of the complete data-processing pipeline.

\begin{figure}[!t]
  \centering
  \includegraphics[width=\linewidth]{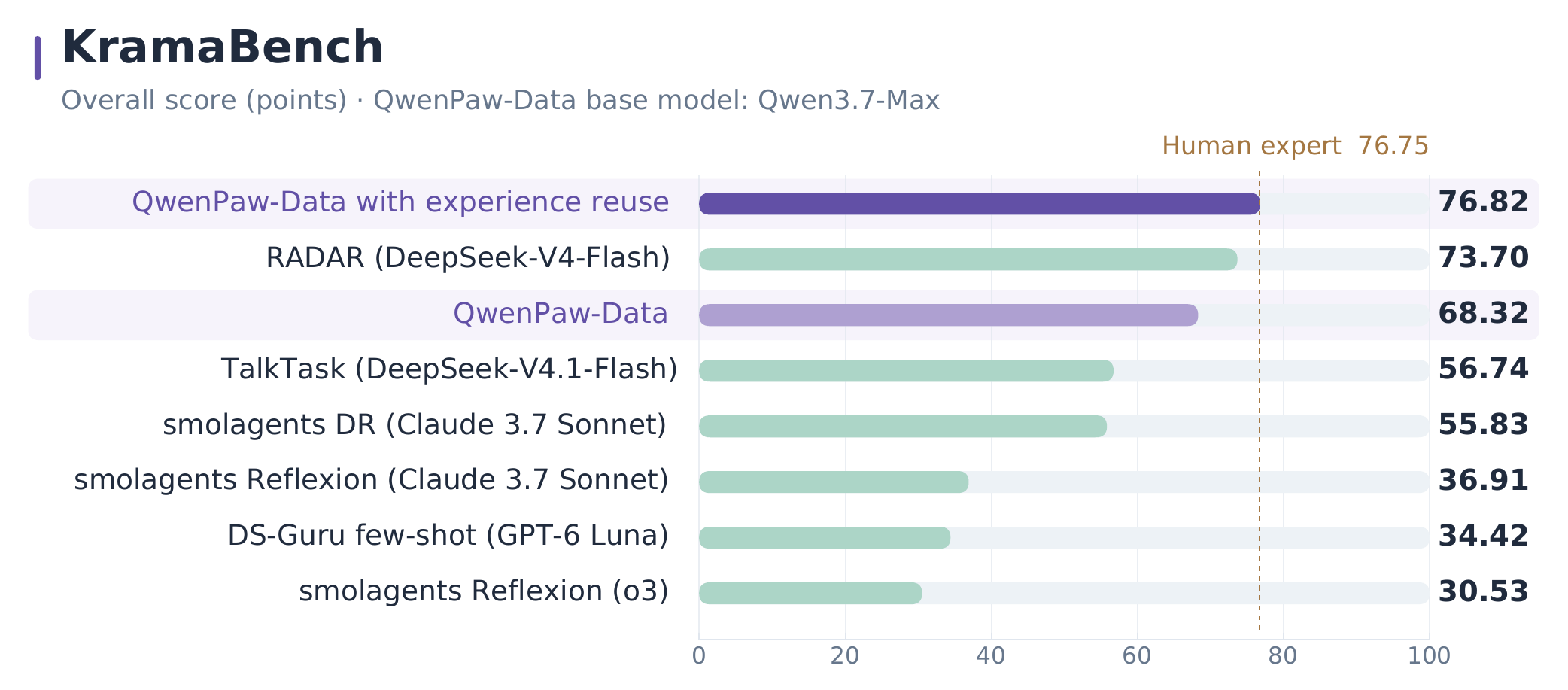}
  \caption{KramaBench end-to-end scores. With Qwen3.7-Max unchanged, experience reuse improves QwenPaw-Data from 68.32 to 76.82, above RADAR at 73.70 and close to the human expert reference of 76.75. The comparison distinguishes the base system from the experience-reuse configuration.}
  \label{fig:eval-krama}
\end{figure}

With Qwen3.7-Max, the base QwenPaw-Data configuration scores \textbf{68.32}. Experience reuse raises the score to \textbf{76.82}, an improvement of \textbf{8.50 points without changing the base model} (Figure~\ref{fig:eval-krama})~\citep{kramaleaderboard}. This is the \textbf{highest system score in the reported comparison}, exceeding RADAR at 73.70 by \textbf{3.12 points}. It also lies 0.07 points above the human expert reference of 76.75. The latter comparison indicates proximity to that benchmark reference, not a statistically established or general advantage over human analysts. The more substantial result is the combination of a clear within-system reuse gain and a lead over the strongest competing system shown.

The pipeline setting exercises the methodological and runtime support in Section~\ref{sec:host}: reusable procedures organize dependent steps, and retained intermediate datasets and operation records connect local computations to downstream work. The reuse configuration makes summarized analytical experience available to subsequent runs. Its gain is consistent with the asset evolution path in Section~\ref{sec:rsi-paths}, where experience becomes reusable guidance rather than remaining only in the originating conversation. The fixed-base-model comparison makes experience reuse a concrete source of improvement to examine alongside the system's end-to-end pipeline performance.

\subsection{DAComp-DA: Delivering Open-Ended Analytical Reports}
\label{sec:eval-dacomp}

DAComp-DA evaluates 100 open-ended analytical tasks over analysis-ready data~\citep{dacomp}. Agents choose an investigative strategy and communicate their findings through reports and visualizations. Evaluation combines hierarchical rubrics for completeness, accuracy, and insightfulness with reference-report comparisons for readability, analytical depth, and visualization. Unlike answer-only tasks, these criteria assess whether an investigation develops into a coherent and well-supported analytical deliverable.

\begin{figure}[!t]
  \centering
  \includegraphics[width=\linewidth]{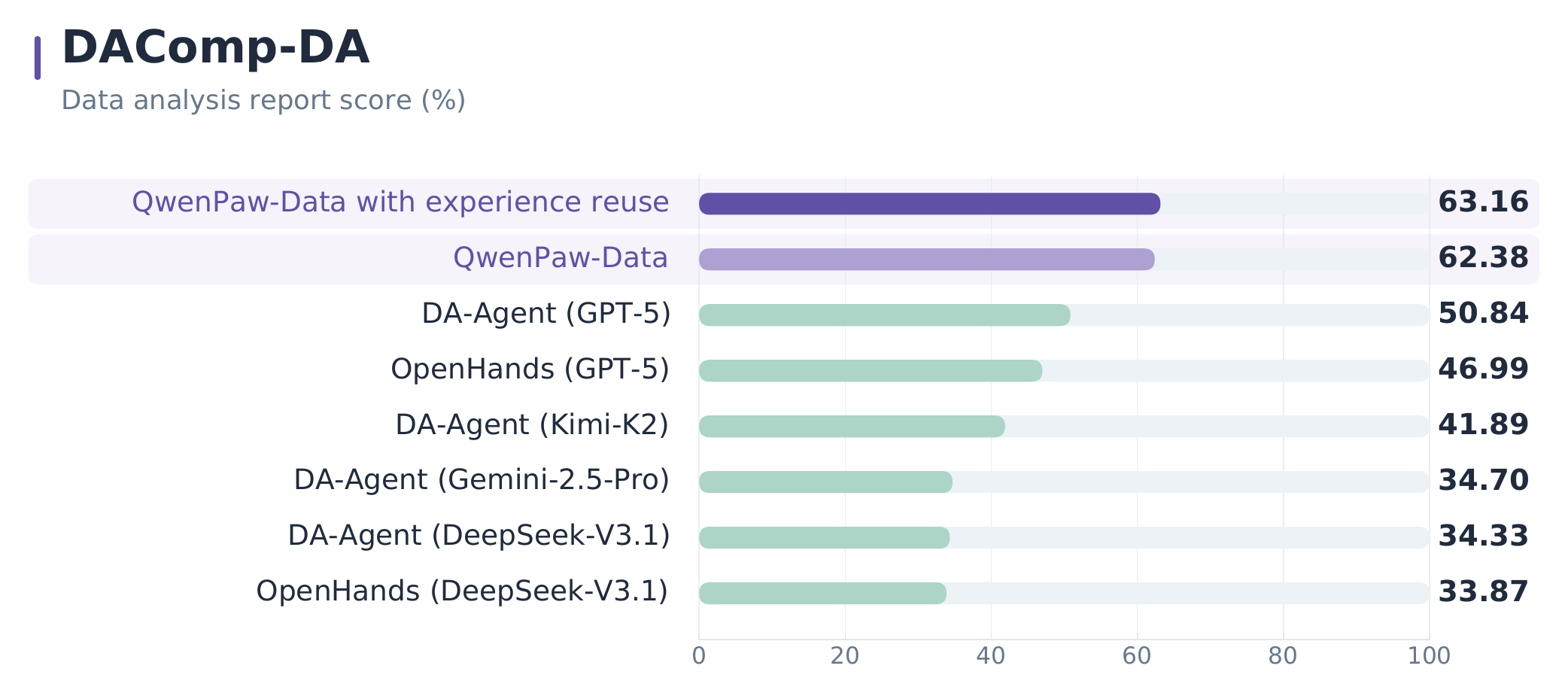}
  \caption{DAComp-DA report scores in the benchmark paper's English DA comparison. QwenPaw-Data scores 62.38\% without experience reuse and 63.16\% with reuse, compared with 50.84\% for the strongest reported baseline, DA-Agent with GPT-5.}
  \label{fig:eval-dacomp}
\end{figure}

Figure~\ref{fig:eval-dacomp} compares QwenPaw-Data with the six highest-scoring baseline configurations in the benchmark paper's English DA evaluation. The base system achieves \textbf{62.38\%}, outperforming the strongest reported baseline, DA-Agent with GPT-5 at 50.84\%, by \textbf{11.54 percentage points}. Experience reuse further improves the score to \textbf{63.16\%}, a gain of \textbf{0.78 percentage points}, with Qwen3.7-Max retained. \textbf{Both QwenPaw-Data configurations lead the reported comparison}. The base-system margin is particularly notable: strong performance is already present before adding experience reuse, extending the system's competitiveness beyond data acquisition and computation to open-ended analytical delivery. Comparisons with other systems concern their full model--harness configurations.

These results align with the division of responsibilities among skill-hub, host, and self-judge in Section~\ref{sec:host}. Methods specify analytical work and checking criteria; execution retains the computations and artifacts supporting a report; and independent assessment examines coverage and evidential support, returning findings for correction. This organization targets omissions and unsupported interpretations that successful code execution alone would not detect. The benchmark scores support the quality of the complete analytical output under its evaluation protocol. The smaller reuse gain than on KramaBench also shows that the benefit of additional guidance depends on the task setting.

\FloatBarrier
\subsection{DataSpace: Verifiable Analytics over Heterogeneous Workspaces}
\label{sec:eval-dataspace}

DataSpace served as the official benchmark for the KDD Cup 2026 Data Agents for Complex Data Analysis competition~\cite{dataspace}. Each task supplies a question and a workspace. The agent must identify the relevant sources, combine evidence across languages and formats, and return the complete result table. Questions and records may appear in Chinese or English. A single calculation can require the agent to apply a rule from a video to records in a SQLite database, using definitions in PDF or Markdown documents and identifiers from CSV or JSON files.

DataSpace measures task accuracy with a deterministic evaluator. It aligns columns independently of their names and positions, normalizes values by type and precision, and compares all rows with the reference table. Repeated rows must occur the correct number of times, and row order must match when the question specifies a sequence.

\begin{figure}[!htbp]
  \centering
  \includegraphics[width=\linewidth]{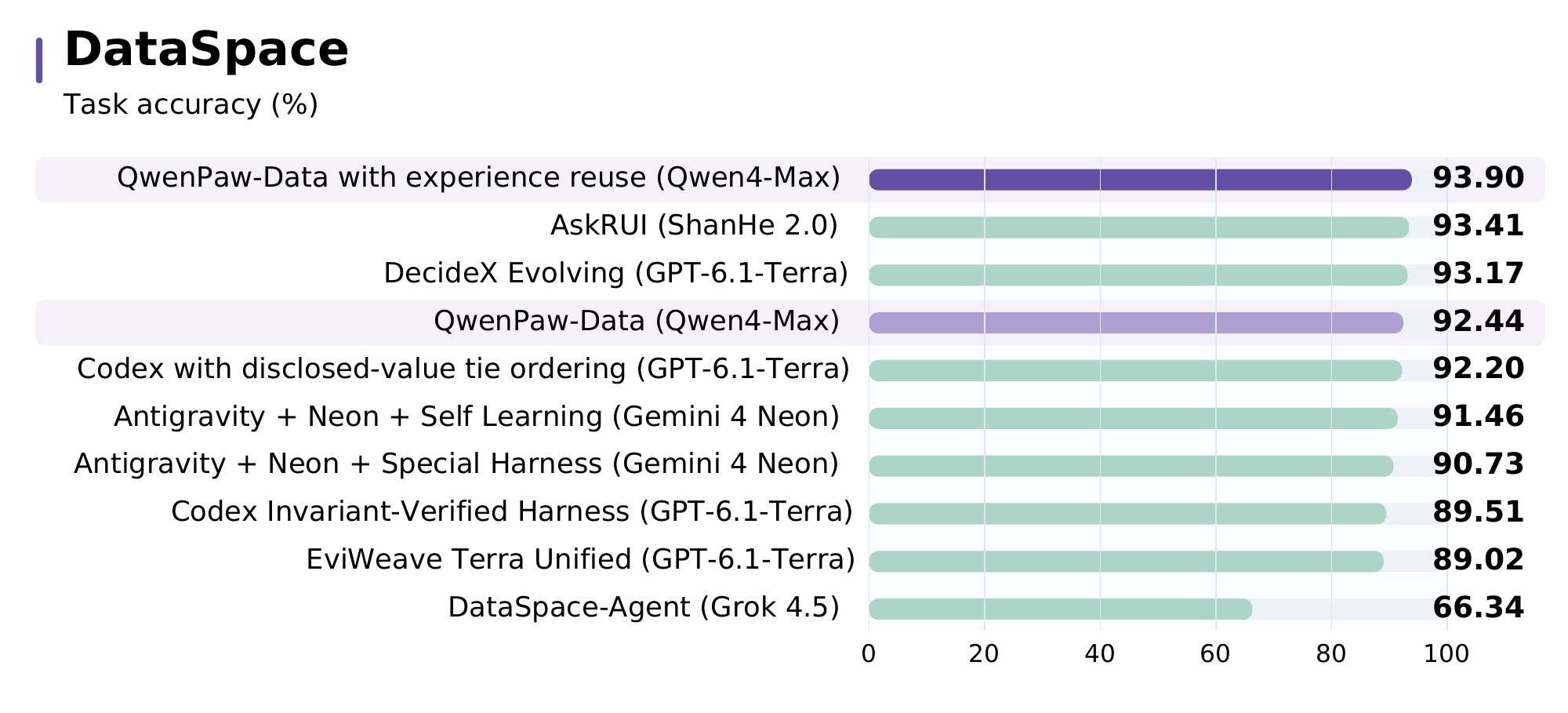}
  \caption{DataSpace task accuracy. With Qwen4-Max, experience reuse improves QwenPaw-Data from 92.44\% to 93.90\%, ahead of AskRUI at 93.41\% and DecideX Evolving at 93.17\%. The base score comes from our evaluation. The public leaderboard reports the other scores~\cite{dataspaceleaderboard}.}
  \label{fig:eval-dataspace}
\end{figure}

With Qwen4-Max, QwenPaw-Data achieves \textbf{92.44\%} task accuracy (Figure~\ref{fig:eval-dataspace}). Experience reuse raises accuracy to \textbf{93.90\%}, a gain of \textbf{1.46 percentage points} with the base model unchanged. This result ranks \textbf{first} on the DataSpace leaderboard~\cite{dataspaceleaderboard}, ahead of AskRUI with ShanHe 2.0 by \textbf{0.49 percentage points} and DecideX Evolving with GPT-6.1-Terra by \textbf{0.73 percentage points}.

The strong base performance of \textbf{92.44\%} illustrates the methodological support provided by Skill-Hub in Section~\ref{sec:skill-hub}. QwenPaw-Data organizes analytical procedures for source discovery, schema linking, multimodal evidence integration, relational operations, and result verification as reusable skills. The agent selectively loads and combines these skills according to the available evidence and analytical requirements, supporting consistent execution across heterogeneous workspaces. The further improvement to \textbf{93.90\%} with experience reuse is consistent with the asset evolution path described in Section~\ref{sec:rsi-paths}. Experience accumulated from previous analyses enriches existing skills with refined guidance on source selection, semantic interpretation, evidence extraction, and output verification, improving end-to-end task accuracy while retaining the same base model.

\FloatBarrier

\subsection{Cross-Benchmark Findings and Experience Reuse}
\label{sec:eval-synthesis}

Strong performance across these distinct task settings supports the integrated system response developed in Section~\ref{sec:system-capabilities}: enterprise and task context guide interpretation, professional methods organize the investigation, and inspectable execution connects computations to their outputs. DAB tests the resulting answer accuracy, BIRD-INTERACT directly exercises continuing intent resolution, and KramaBench and DAComp-DA extend the evidence to multi-stage analysis and report quality. DataSpace tests whether an agent can combine evidence from heterogeneous sources and account for every row in the requested result table. Their combination provides a broader assessment of the data harness than a query-generation benchmark alone.

The experience-reuse results add a distinct observation. With the base model retained, accumulated guidance improves both KramaBench and DAComp-DA, with gains of 8.50 points and 0.78 percentage points under their respective scoring protocols. On DataSpace, experience reuse raises task accuracy from 92.44\% to 93.90\%, a gain of 1.46 percentage points with Qwen4-Max unchanged. These improvements connect task experience to measured changes in analytical performance, supporting the motivation for the broader cross-task improvement framework. Their different magnitudes should not be collapsed into a single improvement rate: the tasks, metrics, and opportunities for reuse differ.

Taken together, the results establish a strong empirical basis for QwenPaw-Data's end-to-end analytical capabilities and demonstrate benefits from experience reuse in the evaluated settings. Component-level attribution, dynamic semantic maintenance, persistent user-specific alignment, and the complete RSI diagnosis--validation--release process require the controlled comparisons and independently reviewed evaluation assets described in Section~\ref{sec:rsi}. For experience reuse, source-separated development and evaluation are also needed to assess transfer beyond the originating tasks. The distinction preserves the central result: \emph{the dedicated data harness performs strongly across multiple analytical regimes, and reusable experience can further improve that performance without changing the base model}.

\FloatBarrier
\Needspace{10\baselineskip}

\section{Conclusion and Future Work}
\label{sec:conclusion}

\subsection{Conclusion}

QwenPaw-Data 2.0 advances enterprise analytics from isolated agent responses toward a \emph{manageable and evolvable agentic data system}. Its central contribution is to connect business meaning, analytical methods, execution evidence, and governed improvement within a coherent architecture. The \emph{data-native}, \emph{intent resolution}, and \emph{human--harness co-evolution} principles organize this response to changing enterprise semantics, progressively clarified user needs, and limitations in analytical capabilities. Together, they establish a system perspective in which delivering an answer and maintaining the conditions for reliable future analysis are complementary responsibilities.

The architecture gives this perspective concrete form. The ontology-based databridge connects business concepts, computational definitions, physical data, and scoped user context. The Execution Support Framework combines reusable methods in skill-hub, stateful and traceable execution in host, and independent assessment in self-judge, keeping analytical work responsive to both evidence and user requirements. Beyond the current task, the proposed improvement loop brings RSI diagnosis and candidate refinement together with shared observability, revision management, evaluation, and scoped release. This separation and coordination of responsibilities is a defining feature of the system: business facts remain distinct from general methods, temporary choices from reusable context, and task corrections from validated capability changes.

The evaluation demonstrates strong performance across complementary analytical settings. QwenPaw-Data achieves \textbf{90.33\%} general-track pass@1 on DataAgentBench and leads the reported closed-weight and open-weight comparisons. On BIRD-INTERACT, it ranks \textbf{first overall on Lite} and \textbf{second overall on Full}, while leading systems using models developed in China on Full. With Qwen3.7-Max retained, experience reuse improves KramaBench from 68.32 to \textbf{76.82}, the highest system score in the reported comparison, and DAComp-DA from 62.38\% to \textbf{63.16\%}; the base DAComp-DA configuration already exceeds the strongest reported baseline by \textbf{11.54 percentage points}. These results establish the breadth of the system's end-to-end analytical capabilities and the value of reusable experience in the evaluated settings. They motivate, rather than replace, further validation of the complete cross-task improvement framework.

The broader contribution is a path toward sustained analytical quality: enterprise knowledge provides meaning, professional methods organize investigation, explicit evidence supports review, and assessed experience informs subsequent work. QwenPaw-Data 2.0 thus extends the focus from what an agent can accomplish on one request to how an enterprise data system can remain useful, inspectable, and adaptable through repeated collaboration.

\subsection{Future Work}

\noindent\textbf{Trajectory-grounded evaluation environments.}\enspace A major opportunity is to turn real analytical work into reproducible environments for evaluation and improvement. Unlike code-oriented settings centered on repositories and execution sandboxes, data analysis depends on datasets, business definitions, and relationships that may be large, sensitive, or continually changing. Future work will investigate reconstructing task-specific environments from recorded operations, dependencies, and artifacts, using bounded snapshots or synthetic data where appropriate. The objective is not merely to produce data on which a workflow runs, but to preserve the conditions that distinguish valid analysis from failure: population rules, join relationships, temporal constraints, and relevant statistical characteristics. Environment fidelity and privacy must be assessed separately; synthetic reconstruction alone does not guarantee confidentiality. Independently reviewed environments could expand the evaluation catalog, support repeatable diagnosis, and provide a stronger foundation for learning from user trajectories without requiring unrestricted retention of the original business data.

\noindent\textbf{Longitudinal and evidence-calibrated harness evolution.}\enspace The next step beyond the observed experience-reuse gains is to evaluate how the complete improvement loop behaves over sequences of tasks. Such evaluation should distinguish changes in enterprise data, user requirements, and harness versions, and measure transfer, regression, user effort, cost, and latency under source-separated development and testing. A promising direction is to combine structured failure diagnosis with explicit acceptance criteria and risk-aware review, allowing the system to choose among scoped reuse, further investigation, release, and retention of the baseline. The recursive scope also includes profiling, experience extraction, and assessment mechanisms themselves. Their improvement requires independent reference outcomes and calibrated checking, rather than a system's changing judgments as its own measure of progress. This would move RSI toward verifiable long-term gains while preserving the ownership and rollback boundaries needed for enterprise use.

\noindent\textbf{From analytical preparation to maintained data engineering.}\enspace Extending the architecture to data preparation and ETL could connect exploratory analysis to the datasets that recurring business work depends on. An investigation often discovers useful extraction, cleaning, integration, and metric-computation procedures; these could become versioned pipelines with explicit input contracts, semantic bindings, and quality checks. Future work will study incremental processing, schema and definition changes, freshness, and dependency-aware reassessment, so that pipeline maintenance preserves business meaning as well as execution correctness. Publishing or modifying persistent datasets also introduces operational responsibilities beyond read-oriented analysis, requiring scoped authorization, idempotent execution, failure recovery, and controlled rollout. The longer-term objective is to connect evidence-grounded investigation, maintained analytical datasets, and governed improvement in one lifecycle, reducing repeated preparation while making its quality and operational effects inspectable.

\label{maintext:end}

\FloatBarrier
\Needspace{8\baselineskip}
\begingroup
\renewcommand{\bibfont}{\small}
\setlength{\bibsep}{2pt}
\bibliographystyle{unsrtnat}
\bibliography{references}

@misc{dab,
  author = {Ma, Ruiying and Shankar, Shreya and Chen, Ruiqi and Lin, Yiming and Zeighami, Sepanta and Ghosh, Rajoshi and Gupta, Abhinav and Gupta, Anushrut and Gopal, Tanmai and Parameswaran, Aditya G.},
  title = {{Can AI Agents Answer Your Data Questions? A Benchmark for Data Agents}},
  year = {2026},
  howpublished = {\href{https://arxiv.org/abs/2603.20576}{arXiv:2603.20576}}
}

@misc{dableaderboard,
  author = {{UC Berkeley EPIC Data Lab and DataAgentBench contributors}},
  title = {{DataAgentBench General-Track Leaderboard: December 8, 2026 Snapshot}},
  year = {2026},
  howpublished = {\href{https://github.com/ucbepic/DataAgentBench/blob/bf0751f801daf90ccf8bcc2b7910313a5e66e4f6/docs/data/leaderboards.json}{Versioned leaderboard}}
}

@misc{birdinteract,
  author = {{BIRD Team}},
  title = {{BIRD-Interact: Re-imagine Text-to-SQL Evaluation via Lens of Dynamic Interactions}},
  year = {2025},
  howpublished = {\href{https://arxiv.org/abs/2510.05318}{arXiv:2510.05318}}
}

@misc{birdleaderboard,
  author = {{BIRD Team}},
  title = {{BIRD-INTERACT Leaderboard}},
  year = {accessed December 11, 2026},
  howpublished = {\href{https://bird-interact.github.io/?userSimulator=all}{Public leaderboard}}
}

@misc{kramaleaderboard,
  author = {{KramaBench Team}},
  title = {{KramaBench Public Leaderboard}},
  year = {accessed December 11, 2026},
  howpublished = {\href{https://kramabench.org/data/benchmark_results.csv}{Leaderboard results}}
}

@misc{kramabench,
  author = {Lai, Eugenie and Vitagliano, Gerardo and Zhang, Ziyu and others},
  title = {{KramaBench: A Benchmark for AI Systems on Data-to-Insight Pipelines over Data Lakes}},
  year = {2025},
  howpublished = {\href{https://arxiv.org/abs/2506.06541}{arXiv:2506.06541}}
}

@misc{dacomp,
  author = {Lei, Fangyu and Meng, Jinxiang and Huang, Yiming and others},
  title = {{DAComp: Benchmarking Data Agents across the Full Data Intelligence Lifecycle}},
  year = {2025},
  howpublished = {\href{https://arxiv.org/abs/2512.04324}{arXiv:2512.04324}}
}

@misc{quickSight,
  author = {{Amazon Web Services}},
  title = {{Generative BI with Quick Sight}},
  year = {accessed December 2026},
  howpublished = {\href{https://docs.aws.amazon.com/quick/latest/userguide/quicksight-gen-bi.html}{AWS user guide}}
}

@misc{qwenpawrepo,
  author = {{QwenPaw-Data Team}},
  title = {{QwenPaw-Data}},
  year = {accessed December 2026},
  howpublished = {\href{https://github.com/agentscope-ai/QwenPaw-Data}{Open-source repository}}
}

@misc{dabsubmissions,
  author = {{UC Berkeley EPIC Data Lab and DataAgentBench contributors}},
  title = {{Maintainer verification of the three Alibaba QwenPaw-Data submissions}},
  year = {2026},
  howpublished = {\href{https://github.com/ucbepic/DataAgentBench/pull/138}{DataAgentBench submission and review}}
}

@misc{openai_codex,
  author       = {{OpenAI}},
  title        = {{Codex}},
  howpublished = {\url{https://developers.openai.com/learn/codex}},
  url          = {https://developers.openai.com/learn/codex},
  urldate      = {2026-12-09},
  note         = {Official documentation. Accessed 2026-12-09}
}

@misc{anthropic_claude_code,
  author       = {{Anthropic}},
  title        = {{Claude Code}: Overview},
  howpublished = {\url{https://code.claude.com/docs/en/overview}},
  url          = {https://code.claude.com/docs/en/overview},
  urldate      = {2026-12-09},
  note         = {Official documentation. Accessed 2026-12-09}
}

@misc{google_gemini_cli,
  author       = {{Google}},
  title        = {{Gemini CLI} Documentation},
  howpublished = {\url{https://geminicli.com/docs/}},
  url          = {https://geminicli.com/docs/},
  urldate      = {2026-12-09},
  note         = {Official documentation. Accessed 2026-12-09}
}

@misc{microsoft_fabric_data_agent,
  author       = {{Microsoft}},
  title        = {{Fabric} Data Agent Creation},
  howpublished = {\url{https://learn.microsoft.com/en-us/fabric/data-science/concept-data-agent}},
  url          = {https://learn.microsoft.com/en-us/fabric/data-science/concept-data-agent},
  urldate      = {2026-12-09},
  note         = {Official documentation. Accessed 2026-12-09}
}

@misc{databricks_genie,
  author       = {{Databricks}},
  title        = {{Genie}},
  howpublished = {\url{https://docs.databricks.com/aws/en/genie/}},
  url          = {https://docs.databricks.com/aws/en/genie/},
  urldate      = {2026-12-09},
  note         = {Official documentation. Accessed 2026-12-09}
}

@misc{snowflake_cortex_analyst,
  author       = {{Snowflake, Inc.}},
  title        = {{Cortex Analyst}},
  howpublished = {\url{https://docs.snowflake.com/en/user-guide/snowflake-cortex/cortex-analyst}},
  url          = {https://docs.snowflake.com/en/user-guide/snowflake-cortex/cortex-analyst},
  urldate      = {2026-12-09},
  note         = {Official documentation. Accessed 2026-12-09}
}

@misc{snowflake_cortex_agents,
  author       = {{Snowflake, Inc.}},
  title        = {{Cortex Agents}},
  howpublished = {\url{https://docs.snowflake.com/en/user-guide/snowflake-cortex/cortex-agents}},
  url          = {https://docs.snowflake.com/en/user-guide/snowflake-cortex/cortex-agents},
  urldate      = {2026-12-09},
  note         = {Official documentation. Accessed 2026-12-09}
}

@misc{google_bigquery_conversational_analytics,
  author       = {{Google Cloud}},
  title        = {Conversational Analytics Overview: {BigQuery}},
  howpublished = {\url{https://docs.cloud.google.com/bigquery/docs/conversational-analytics}},
  url          = {https://docs.cloud.google.com/bigquery/docs/conversational-analytics},
  urldate      = {2026-12-09},
  note         = {Official documentation. Accessed 2026-12-09}
}

@misc{google_looker_conversational_analytics,
  author       = {{Google Cloud}},
  title        = {{Looker} Conversational Analytics Overview},
  howpublished = {\url{https://docs.cloud.google.com/looker/docs/conversational-analytics-overview}},
  url          = {https://docs.cloud.google.com/looker/docs/conversational-analytics-overview},
  urldate      = {2026-12-09},
  note         = {Official documentation. Accessed 2026-12-09}
}

@misc{alibaba_quickbi_smartq,
  author       = {{Alibaba Cloud}},
  title        = {{Quick BI Smart Q}: {AI} Agents and Multi-Agent Architecture},
  year         = {2026},
  month        = may,
  howpublished = {\url{https://www.alibabacloud.com/help/en/quick-bi/user-guide/smartq}},
  url          = {https://www.alibabacloud.com/help/en/quick-bi/user-guide/smartq},
  urldate      = {2026-12-09},
  note         = {Official documentation, updated May 26, 2026. Accessed 2026-12-09}
}

@misc{aws_quicksight_generative_bi,
  author       = {{Amazon Web Services}},
  title        = {Generative {BI} with {Amazon QuickSight}},
  howpublished = {\url{https://docs.aws.amazon.com/quick/latest/userguide/quicksight-gen-bi.html}},
  url          = {https://docs.aws.amazon.com/quick/latest/userguide/quicksight-gen-bi.html},
  urldate      = {2026-12-09},
  note         = {Official documentation. Accessed 2026-12-09}
}

@misc{salesforce_tableau_agent,
  author       = {{Tableau}},
  title        = {Explore Your Data with {Tableau Agent}},
  howpublished = {\url{https://help.tableau.com/current/pro/desktop/en-us/desktop_einstein.htm}},
  url          = {https://help.tableau.com/current/pro/desktop/en-us/desktop_einstein.htm},
  urldate      = {2026-12-09},
  note         = {Official documentation. Accessed 2026-12-09}
}

@misc{microsoft_powerbi_copilot,
  author       = {{Microsoft}},
  title        = {{Copilot} for {Power BI} Overview},
  howpublished = {\url{https://learn.microsoft.com/en-us/power-bi/create-reports/copilot-introduction}},
  url          = {https://learn.microsoft.com/en-us/power-bi/create-reports/copilot-introduction},
  urldate      = {2026-12-09},
  note         = {Official documentation. Accessed 2026-12-09}
}

@misc{chong2026evoontology,
  author        = {Chong, Meiduo and Zhang, Shaolei and Fan, Ju and Du, Xiaoyong},
  title         = {{EvoOntology}: A Self-Evolving Ontology Layer for Data Agents},
  year          = {2026},
  howpublished  = {arXiv preprint arXiv:2609.15779},
  eprint        = {2609.15779},
  archivePrefix = {arXiv},
  doi           = {10.48550/arXiv.2609.15779},
  url           = {https://arxiv.org/abs/2609.15779}
}

@misc{anthropic_self_service_analytics,
  author       = {Cherry, Josh and Peng, Clement and Jiao, Johanne and Leder, Justin and Chang, Chen},
  title        = {How {Anthropic} Enables Self-Service Data Analytics with {Claude}},
  year         = {2026},
  month        = jun,
  date         = {2026-06-03},
  howpublished = {\url{https://claude.com/blog/how-anthropic-enables-self-service-data-analytics-with-claude}},
  url          = {https://claude.com/blog/how-anthropic-enables-self-service-data-analytics-with-claude},
  urldate      = {2026-12-09},
  note         = {Anthropic engineering case study. Published June 3, 2026. Accessed 2026-12-09}
}

@misc{zeng2026qwenpawdata,
  author        = {Zeng, Tianjing and Hong, Yuntao and Ding, Zhongjun and Liu, Dandan and Mei, Yinan and Su, Yunxiang and Wang, Yiming and Zhang, Xiaojian and Zhu, Jingyu and Zhu, Junhao and Liang, Zhuowen and Peng, Jiazhen and Weng, Lianggui and Ding, Zhihao and Yi, Kerui and Wang, Qifeng and Zhu, Rong and Ding, Bolin and Mou, Liyu and Zhou, Jingren},
  title         = {{QwenPaw-Data}: Bridging Facts, Methodology, and Execution for Autonomous Enterprise Data Analytics},
  year          = {2026},
  howpublished  = {arXiv preprint arXiv:2607.11019},
  eprint        = {2607.11019},
  archivePrefix = {arXiv},
  primaryClass  = {cs.AI},
  doi           = {10.48550/arXiv.2607.11019},
  url           = {https://arxiv.org/abs/2607.11019}
}

@misc{dataspace,
  author = {Li, Boyan and Liang, Zhuowen and Xie, Yupeng and Lin, Xiaotian and Luo, Tianqi and Liu, Xinyu and Zhu, Yizhang and Peng, Zhangyang and Li, Yuan and Zhang, Zhengxuan and Zhang, Jiayi and Tang, Nan and Li, Guoliang and Luo, Yuyu},
  title = {{DataSpace: Benchmarking Data Agents for Verifiable Analytics over Heterogeneous Workspaces}},
  year = {2026},
  howpublished = {\href{https://arxiv.org/abs/2608.03451}{arXiv:2608.03451}}
}

@misc{dataspaceleaderboard,
  author = {{DataSpace Team}},
  title = {{DataSpace Public Leaderboard}},
  howpublished = {\href{https://dataspace-bench.github.io/}{Leaderboard results}, December 18, 2026}
}
\endgroup


\end{document}